\documentclass{article} 
\usepackage{iclr2027_conference,times}

\usepackage{amsmath,amsfonts,bm}

\def\eqref#1{equation~\ref{#1}}

\def\1{\bm{1}}

\DeclareMathAlphabet{\mathsfit}{\encodingdefault}{\sfdefault}{m}{sl}
\SetMathAlphabet{\mathsfit}{bold}{\encodingdefault}{\sfdefault}{bx}{n}

\usepackage{hyperref}
\usepackage{url}
\usepackage{graphicx}
\usepackage{booktabs}
\usepackage{multirow} 
\usepackage{array}
\usepackage{subcaption}
\usepackage{enumitem}
\iclrfinalcopy 
\usepackage{xcolor}

\title{OR-Talk: Occlusion-Robust Lip Synchronization via Selective Appearance Transport}

\author{
Zhiming Gao$^{1}$\thanks{Equal contribution.}
\quad
Zhupeng Jiang$^{1}$\footnotemark[1]
\quad
Yujing Ren$^{1}$
\quad
Xinyi Jiang$^{1}$
\quad
Wenzhu Yang$^{2}$
\\[1mm]
\hspace{0.05em} \bfseries Yujian Liu$^{3}$ 
\quad
Peng Cao$^{4}$
\quad
Xiaoli Liu$^{1}$\thanks{Corresponding author.}
\\[2mm]
$^{1}$AiShiWeiLai AI Research, Beijing, China
\\
$^{2}$Jilin University, Changchun, China
\\
$^{3}$South China University of Technology, Guangzhou, China 
\\
$^{4}$Northeastern University, Shenyang, China
}

\begin{document}
\AtBeginDocument{
  \setlength{\abovedisplayskip}{1pt} 
  \setlength{\belowdisplayskip}{1.5pt} 
  \setlength{\textfloatsep}{6pt} 
  \setlength{\intextsep}{0pt}    
  \setlength{\floatsep}{10pt} 
}

\maketitle
\fancyhead[L]{Preprint}

\begin{abstract}
Audio-driven lip synchronization modifies mouth motion according to a target speech signal while preserving identity and head pose. Under facial occlusion, existing methods often distort or remove foreground occluders, since preserving occluder appearance conflicts with audio‑driven control of mouth shape. We propose OR-Talk, which formulates occluder recovery as an appearance transport problem. Based on this formulation, we introduce Occlusion Adaptive Transport (OAT) to selectively transfer the appearance cues needed for occluder reconstruction from the identity features to the decoder. To avoid leaking mouth information during this process, we construct paired identity conditions with matched head poses but different mouth shapes. This design preserves occluder appearance while keeping the mouth shape controlled by the input audio. Experiments show competitive performance on standard benchmarks and substantially improved robustness to facial occlusion. Under 50--100\% mouth occlusion, OR-Talk improves PSNR by 6.65~dB and reduces OCC-E by 51.6\% compared with X-Dub.
\end{abstract}
\section{Introduction}
\vspace{-4.7pt}
\label{sec:intro}
Lip synchronization aims to modify mouth shape in a portrait video according to a target audio signal while preserving the original identity and head pose. It has been widely applied to visual dubbing~\citep{prajwal2019towards,xie2021towards}, digital avatars~\citep{thies2020neural,zielonka2023instant}, and video conferencing~\citep{wang2021one,mukhopadhyay2024diff2lip}. Existing methods have explored GAN-based generation~\citep{prajwal2020wav2lip,guan2023stylesync,zhang2023dinet,zhou2020makeittalk,park2022synctalkface}, diffusion-based synthesis~\citep{bigioi2024speech,du2023dae,zhang2023dream,li2024latentsync,yu2026soulx,yu2024make}, and pose-appearance disentanglement~\citep{zhang2024musetalk,yu2024make,tan2024edtalk,yao2024fd2talk}, substantially improving visual fidelity, audio-visual synchronization, and controllability. Despite these advances, most existing methods focus on clearly visible faces and rarely consider foreground occlusions. Such occlusions are common in practical scenarios, where failure to preserve foreground objects can introduce noticeable artifacts and degrade generation quality. This makes robustness to facial occlusion an important problem in practical lip synchronization.

Facial occlusion introduces a challenge to audio-driven lip synchronization. Preserving an occluding object requires fine-grained appearance cues from the reference identity, whereas directly transferring dense identity features may also expose the reference mouth shape, providing a visual shortcut. This creates an inherent conflict between occluder appearance preservation and audio-driven mouth shape. Based on this observation, we argue that occluder recovery should be viewed as a selective appearance transport process, where only appearance information relevant to occluder reconstruction is transferred to the generated frame while mouth articulation remains controlled by the target audio.

To this end, we propose OR-Talk, an occlusion-robust lip synchronization framework. At its core, we introduce Occlusion Adaptive Transport (OAT), which selectively retrieves and transfers appearance cues from the identity branch to the generated frame. To prevent the appearance transport from leaking the reference mouth shape, we construct pose-aligned identity conditions with different mouth shapes. To further provide a suitable representation for selective transport, OR-Talk separately models identity appearance, head pose, and audio-driven mouth articulation through identity, pose, and audio branches and introduces Adaptive Audio Condition Injection (AACI) to coordinate visual and audio features during generation. In addition, we establish an occlusion-specific evaluation protocol and introduce Occlusion Error (OCC-E) to directly quantify reconstruction quality in occluded regions. 

In summary, our main contributions are as follows:
\begin{itemize}[
    labelsep=0.4em,
    itemsep=0pt,
    parsep=0pt,
    topsep=-2pt,
    ]
    \item We identify the tension between occluder appearance preservation and audio-driven mouth control as a key challenge in occluder recovery.
    \item We introduce occluder recovery as selective appearance transport under audio-driven motion generation.
    \item We propose a real-time GAN-based framework with OAT and pose-aligned identity conditions, achieving improved occlusion robustness and competitive performance across multiple benchmarks. We further assess performance under occlusion through a user study on CelebV-Text and a quantitative evaluation on real-world videos we collected.
\end{itemize}
\vspace{-4.7pt}
\section{Related Work}
\vspace{-5.7pt}
\label{related work}
\subsection{Audio-Driven Lip Synchronization}
\vspace{-4.7pt}
Early audio-driven lip synchronization methods primarily focused on reconstructing the mouth region while preserving the surrounding face. Wav2Lip~\citep{prajwal2020wav2lip} established effective audio-visual synchronization supervision, while DINet~\citep{zhang2023dinet} and IP-LAP~\citep{zhong2023identity} improved reconstruction through reference feature deformation and landmark guidance. Later work sought greater control over facial motion. VideoReTalking~\citep{cheng2022videoretalking} separates expression normalization from lip synchronization, while GC-AVT~\citep{liang2022expressive} and EDTalk~\citep{tan2024edtalk} disentangle facial motion factors to enable finer control over articulation, pose, and expression.

More recent work improves synthesis quality and efficiency through latent-space generation and stronger separation of appearance and motion. MuseTalk~\citep{zhang2024musetalk} performs efficient latent-space inpainting, while LatentSync~\citep{li2024latentsync} strengthens audio conditioning in diffusion-based synthesis to reduce visual shortcuts. FD2Talk~\citep{yao2024fd2talk} and Make Your Actor Talk~\citep{yu2024make} further separate facial factors or speech-driven motion from appearance generation. Despite this progress, foreground occluder preservation remains less explored. X-Dub~\citep{he2025inpainting} uses generative bootstrapping to train a mask-free dubbing model that can preserve foreground occluders. OR-Talk instead treats occluder recovery as selective appearance transport, using pose-aligned identity conditions with different mouth shapes to reduce reference mouth leakage during training.

\vspace{-4.7pt}
\subsection{Occlusion-Robust Generation and Deformable Feature Fusion}
\vspace{-4.7pt}
Facial occlusion has been extensively studied in face segmentation, recognition, and reconstruction, where synthetic occluders are commonly introduced to improve robustness to foreground objects~\citep{yin2022faceocc,voo2022delving}. FaceOcc~\citep{yin2022faceocc} collects diverse real-world occlusions including hands, glasses, and microphones, while ~\citet{voo2022delving} propose both naturalistic and random synthetic occlusion generation strategies and show that diverse synthetic occlusions can improve robustness even to unseen occluders. In lip synchronization, the problem is more constrained because the model must preserve the foreground occluder while simultaneously replacing the original mouth shape with a new one driven by the target audio.

Deformable convolution and deformable attention provide flexible mechanisms for aggregating spatially displaced features. Deformable Convolutional Networks~\citep{dai2017deformable} introduce learnable sampling offsets to adapt convolutional receptive fields to object geometry, and DCNv2~\citep{zhu2019deformable} further improves this mechanism with modulation of sampling responses. Deformable DETR~\citep{zhu2020deformable} extends this idea to attention by attending to a small set of learned sampling locations around each query, substantially reducing the cost of dense global attention. Deformable Attention Transformer~\citep{xia2022vision} further demonstrates that data-dependent sparse sampling allows attention to focus on relevant regions while suppressing interference from unrelated features. Inspired by these properties, OR-Talk introduces OAT to selectively retrieve occlusion-related appearance features from the identity branch through region-constrained sparse sampling.
\vspace{-4.7pt}
\section{Method}
\vspace{-5.7pt}
\label{method}
\subsection{Overview}
\begin{figure}[t]
\centering
\includegraphics[width=\textwidth]{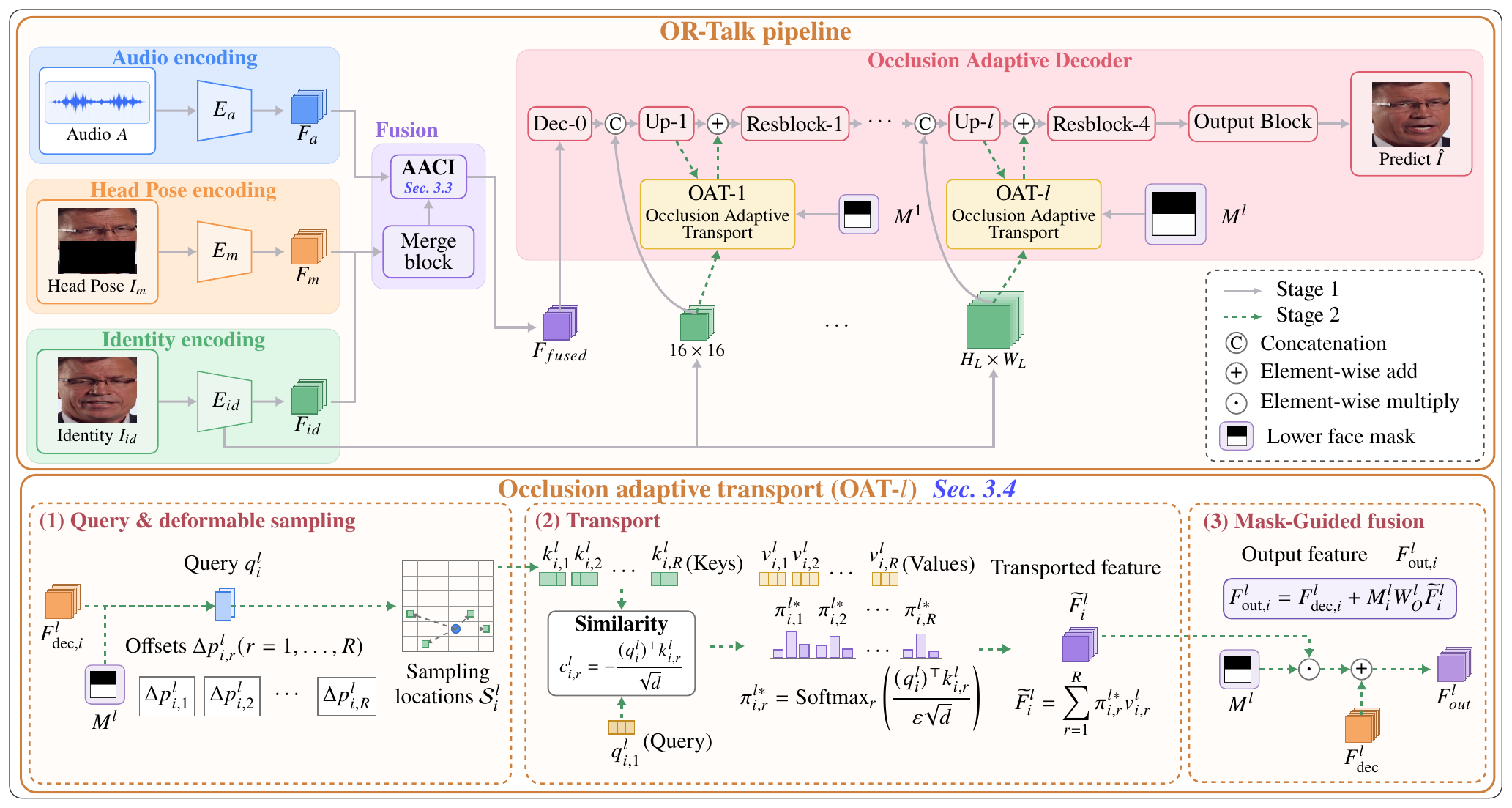}
\vspace{-18.7pt}
\caption{Overview of the OR-Talk.}
\label{fig:pipeline}
\end{figure}

\vspace{-4.7pt}
As shown in Figure~\ref{fig:pipeline}, the proposed framework consists of an audio encoder $E_a$, a head pose encoder $E_m$, an identity encoder $E_{\mathrm{id}}$, and an Occlusion Adaptive Decoder (OAD) $D$. The audio encoder extracts speech representations $F_a$ to drive lip movements. The head pose encoder extracts $F_m$ to provide head pose and background context. The identity encoder extracts a global identity feature $F_{\mathrm{id}}$ together with multiscale dense appearance features $F_{\mathrm{dense}}$. $F_m$ and $F_{\mathrm{id}}$ are first fused through a merge block to form a unified visual representation. The AACI module then introduces audio information into this representation, and the OAD decodes the resulting features to generate realistic face frames with accurate lip synchronization.

The model is trained in two stages. Stage I learns a base model that separates identity appearance, head pose, and audio-driven lip shape. In Stage II, the Stage I model is frozen, and only the components introduced for occlusion robustness are optimized. To support this adaptation, synthetic occluders are randomly applied to both the identity image and the masked head pose image to simulate different occlusion conditions. To prevent target mouth information from leaking through the identity branch, we also construct pose-aligned identity images with different mouth shapes. Based on these, OAT selectively transfers multiscale identity features to the decoder for better occluder reconstruction. During inference, we use the full model obtained after Stage II training.

Given an identity image $I_{\mathrm{id}}$, a masked head pose image $I_m$, audio $A$, and a lower face mask $M$, the generation process is formulated as:
\begin{equation}
    \hat{I}^{(s)}=
    \begin{cases}
    G_1(I_{\mathrm{id}}, I_m, A), & s=1, \\
    G_2(I_{\mathrm{id}}, I_m, M, A), & s=2,
    \end{cases}
\end{equation}
where $s$ denotes the training stage. The generated frame is expected to preserve identity, follow the target head pose, and maintain accurate audio-visual synchronization.


\vspace{-4.7pt}
\subsection{Separate Condition Representation Learning}
\vspace{-4.7pt}
\label{sec:Identity_and_Motion_Decoupling}
We use an identity encoder, a head pose encoder, and an audio encoder to explicitly separate identity appearance, head pose, and audio conditions, reducing their entanglement in audio-driven lip synchronization.

\vspace{-5.7pt}
\noindent\textbf{Audio encoder.} The audio encoder extracts speech representations to drive mouth shapes and produces a latent audio feature $F_a$. To support spatial alignment and fusion with visual features, we map $F_a$ into a compact $16 \times 16$ spatial representation. This representation connects speech cues with local mouth regions and nearby facial context, allowing more effective fusion with identity and pose features during decoding.

\vspace{-5.7pt}
\noindent\textbf{Head pose encoder.} The head pose encoder extracts head pose and background context from a masked head pose image to guide the target head pose during generation. To prevent visual shortcuts, the mouth region is masked before encoding, removing access to the target mouth shape and avoiding ground truth lip leakage. The encoder therefore captures pose information, including head pose and partial background layout, from the remaining visible regions. This design preserves the target head pose while allowing the mouth shape to be controlled by the audio representation.

\vspace{-5.7pt}
\noindent\textbf{Identity encoder.} The identity encoder extracts representations that preserve identity from the reference face. It produces a global identity feature and dense identity features. The global feature captures overall facial appearance, while the dense features provide detailed spatial cues for local facial reconstruction.

Detailed architectural configurations of the audio, head pose, and identity encoders, as well as the hierarchical decoder, are provided in Appendix~\ref{app:architecture}.

\vspace{-4.7pt}
\subsection{Adaptive Audio Condition Injection}
\vspace{-4.7pt}
\label{sec:aaci}
Audio and visual features play different roles in lip synchronization. The pose feature $F_m$ provides the target head pose, while the audio feature $F_a$ mainly determines the phoneme dependent mouth shape. Directly concatenating or uniformly injecting these features requires the decoder to implicitly determine their relative contributions. Too much audio information may overwrite visual structure and cause unstable facial appearance, while an overly strong visual condition may weaken the audio-driven mouth shape. Inspired by the adaptive fusion mechanism~\citep{dai2021attentional}, we design an AACI module to adaptively balance audio and visual features based on their joint representation.

After merging $F_{\mathrm{id}}$ and $F_m$ into a unified visual representation $F_v$ and spatially aligning $F_v$ with $F_a$, we compute their joint representation $F_{\mathrm{av}}=F_v+F_a$ and predict an adaptive modulation weight:
\begin{equation} 
w = \sigma\left(
\Psi_{\mathrm{local}}(F_{\mathrm{av}})
+
\Psi_{\mathrm{global}}(F_{\mathrm{av}})
\right),
\end{equation}
where $\sigma(\cdot)$ denotes the sigmoid function. The local branch $\Psi_{\mathrm{local}}$ uses two convolutional layers to capture local relations, while the global branch $\Psi_{\mathrm{global}}$ applies global average pooling followed by a two-layer MLP to capture global information. The fused feature is then computed as:
\begin{equation} 
F_{\mathrm{fused}}
=
w\odot F_v + (1-w)\odot F_a,
\end{equation}
where $\odot$ denotes element wise multiplication. The learned weight $w$ provides an adaptive balance between visual and audio features.

\vspace{-4.7pt}
\subsection{Occluder Preservation in Lip Synchronization}
\vspace{-4.7pt}
\label{sec:Occlusion-Aware_Adaptation}
Building on the separate condition encoding in Stage I, Stage II further focuses on preserving foreground occluders during lip synchronization. The model needs to preserve the appearance of the occluder while keeping the mouth shape controlled by the input audio. To achieve this, we treat occluders as appearance information carried by the identity image and formulate their reconstruction as an appearance transport process. Relevant appearance features are then selectively transferred from the identity branch to the corresponding regions of the generated frame.

To support appearance transport in Stage II, the identity image should be spatially aligned with the masked head pose image $I_m$. Directly using a target frame with the same pose would also reveal the target mouth shape. We therefore use the factorized control learned in Stage I to construct pose-aligned identity images with different mouth shapes. These images preserve the target pose while changing the original mouth shape, providing suitable identity conditions without exposing the target mouth content. Based on these pairs, we synthesize occluders at the same locations on both the identity image and the masked head pose image using the same occluder and geometric transformation.

\vspace{-4.7pt}
\subsubsection{Pose-Aligned Paired Data Construction}
\vspace{-4.7pt}
\label{sec:pose-aligned-paired-data-construction}
To construct identity conditions that preserve the target head pose while containing different mouth shapes, we use the Stage I model to synthesize a pose-aligned identity image as:
\begin{equation}
I_{\mathrm{id}}^{\mathrm{fake}}
=
G_1(I_{\mathrm{id}}, I_m, A'),
\end{equation}
where $G_1$ is the Stage I model, $I_{\mathrm{id}}$ is the identity image, $I_m$ is the masked head pose image that provides the target pose, and $A'$ is sampled from a different segment of the target audio $A$. Thus, $I_{\mathrm{id}}^{\mathrm{fake}}$ preserves the target head pose while containing a different mouth shape.

During Stage II training, fake identity images and synthetic occlusion are introduced with probability $\rho_{\mathrm{occ}}$. The Stage II model is trained as:

\begin{equation}
    \hat{I}^{(z)}
    =
    G_2\left(
    \tilde{I}_{\mathrm{id}}^{(z)},
    \tilde{I}_{m}^{(z)},
    M,
    A
    \right),
\end{equation}
where $z \sim \mathrm{Bernoulli}(\rho_{\mathrm{occ}})$ is a binary indicator that determines whether the pose-aligned fake identity image is used and synthetic occlusion is applied, and $\rho_{\mathrm{occ}}$ denotes the occlusion probability. $\hat{I}^{(z)}$ denotes the generated frame under the condition $z$. $G_2$ is the Stage II model, which takes the identity input $\tilde{I}_{\mathrm{id}}^{(z)}$, the masked head pose input $\tilde{I}_{m}^{(z)}$, the lower face mask $M$, and the audio condition $A$ as input. When $z=0$, no synthetic occlusion is applied. When $z=1$, synthetic occluders are first added to the pose-aligned identity image and the unmasked head pose image. The lower-face mask is then applied to the occluded head pose image. The same occlusion augmentation is also applied to the ground truth frame to construct the corresponding supervision target. This spatial alignment allows us to place the same synthetic occluder at corresponding locations in the synthesized identity image and the head pose image using the same geometric transformation. We then apply the lower-face mask to the occluded head pose image.

\vspace{-4.7pt}
\subsubsection{Occlusion Adaptive Transport}
\vspace{-4.7pt}
Although the pose-aligned paired data reduce direct mouth leakage, they do not determine which identity features should be transferred to the generated frame. Direct skip fusion may transfer irrelevant appearance features. We therefore propose OAT to perform appearance transport between the identity branch and the decoder.

At the $l$-th skip level, OAT transfers appearance features from the dense identity feature
$F_{\mathrm{dense}}^{l}$ to the decoder feature $F_{\mathrm{dec}}^{l}$, where $F_{\mathrm{dense}}^{l}, F_{\mathrm{dec}}^{l}\in \mathbb{R}^{B\times C_l\times H_l\times W_l}$. To avoid unrestricted identity injection, the transport is activated only within the resized lower face mask $M^{l}\in\{0,1\}^{H_l\times W_l}$. For each decoder location $p_i^{l}$ satisfying $M_i^{l}=1$, we first construct a query from the current decoder feature $q_i^l=W_Q^lF_{\mathrm{dec},i}^l$ and use it to predict $R$ deformable sampling offsets, $\Delta p_{i,r}^l=W_{\Delta p}^{l,r}q_i^l, \qquad r=1,\ldots R$. Each offset specifies a candidate source location $p_i^{l}+\Delta p_{i,r}^{l}$ on the dense identity feature map. We then retrieve the corresponding keys and values from these sampled locations:
\begin{equation}
\begin{aligned}
k_{i,r}^l
&=W_K^lF_{\mathrm{dense}}^l
\left(p_i^l+\Delta p_{i,r}^l\right),\\
v_{i,r}^l
&=W_V^lF_{\mathrm{dense}}^l
\left(p_i^l+\Delta p_{i,r}^l\right).
\end{aligned}
\end{equation}
We define the local transport cost as:
\begin{equation}
c_{i,r}^l
=
-\frac{(q_i^l)^\top k_{i,r}^l}{\sqrt{d}}.
\end{equation}
We optimize an entropy regularized local appearance matching objective:
\begin{equation}
\pi_i^{l*}
=
\arg\min_{\pi_i^l\in\Delta^R}
\left[
\sum_{r=1}^{R}\pi_{i,r}^lc_{i,r}^l
+
\varepsilon\sum_{r=1}^{R}
\pi_{i,r}^l\log\pi_{i,r}^l
\right],
\label{eq:local_transport}
\end{equation}
where $\Delta^R$ denotes the probability simplex and $\varepsilon$
is the entropy regularization coefficient. This objective encourages the transport weights to favor sampled identity features with lower matching costs while maintaining a smooth local distribution. As derived in
Appendix~\ref{app:ot_derivation}, ~\eqref{eq:local_transport}
admits the following closed-form solution:
\begin{equation}
\pi_{i,r}^{l*}
=
\operatorname{Softmax}_{r}
\left(
\frac{(q_i^l)^\top k_{i,r}^l}
{\varepsilon\sqrt{d}}
\right).
\label{eq:mdaf_attention}
\end{equation}
Thus, the local appearance transport can be efficiently implemented as deformable cross-attention over the sampled identity features. The transported appearance feature is computed as:
\begin{equation}
\widetilde F_i^l
=
\sum_{r=1}^{R}\pi_{i,r}^{l*}v_{i,r}^l.
\label{eq:mdaf_transport}
\end{equation}
Finally, OAT injects the transported feature through mask-guided
residual fusion:
\begin{equation}
F_{\mathrm{out},i}^l
=
F_{\mathrm{dec},i}^l
+
M_i^lW_O^l\widetilde F_i^l.
\label{eq:mdaf_fusion}
\end{equation}
where $W_O^l$, $W_{\Delta p}^{l,r}$, $W_K^l$, $W_V^l$ and $W_Q^l$ are learnable projections. The deformable attention retrieves spatially displaced appearance features, while the mask restricts their injection to the designated decoder region. Together with the pose-aligned paired data construction in Section~\ref{sec:pose-aligned-paired-data-construction}, OAT transfers appearance cues associated with occlusion without directly exposing the target mouth shape.

\vspace{-4.7pt}
\subsection{Training Objectives}
\vspace{-4.7pt}
\label{sec:loss}
Following existing works~\citep{prajwal2020wav2lip,zhang2023dinet,chen2025imtalker}, we train the proposed framework using a combination of reconstruction, perceptual, adversarial, and synchronization objectives. 
The overall training objective is defined as:
\begin{equation}
\mathcal{L}
=
\lambda_{1}\mathcal{L}_{1}
+
\lambda_{\mathrm{p}}\mathcal{L}_{\mathrm{p}}
+
\lambda_{\mathrm{m}}\mathcal{L}_{\mathrm{m}}
+
\lambda_{\mathrm{g}}\mathcal{L}_{\mathrm{g}}
+
\lambda_{\mathrm{s}}\mathcal{L}_{\mathrm{s}},
\end{equation}
where $\lambda_{1}$, $\lambda_{\mathrm{p}}$, $\lambda_{\mathrm{m}}$, $\lambda_{\mathrm{g}}$ and $\lambda_{\mathrm{s}}$ are the corresponding loss weighting coefficients. Detailed formulations of these objectives are provided in Appendix~\ref{app:training_objectives}.


\vspace{-4.7pt}
\section{Experiments}
\vspace{-5.7pt}
\label{exps}
\subsection{Experimental setup}
\vspace{-4.7pt}
\label{experimental_setups}
\noindent\textbf{Datasets. }We train our model on HDTF~\citep{zhang2021flow}, LRS2~\citep{Afouras18c}, and VoxCeleb2~\citep{chung2018voxceleb2}. We exclude videos with poor audio-visual synchronization, low-resolution faces, or partially visible faces. For evaluation, we randomly select 90 videos from each dataset before training and exclude them from the training set. We additionally use 30 videos from CelebV-HQ~\citep{zhu2022celebv} for cross-identity evaluation. We also construct an occlusion-specific test set to evaluate robustness to facial occlusion. To avoid ground truth mouth leakage from the original videos, we first reconstruct the mouth region in the identity frames and then add synthetic occluders. More details are provided in Appendix~\ref{sec:occlusion_evaluation_dataset}.

\vspace{-5.7pt}
\noindent\textbf{Implementation Details. }
All video frames are cropped to the face region and resized to $256 \times 256$. The audio is resampled to 16 kHz and converted into mel-spectrogram features. Our method is implemented in PyTorch and trained using the Adam optimizer~\citep{kingma2014adam} on two NVIDIA A800 GPUs. Stage I trains the base lip synchronization model, while Stage II freezes the base model and optimizes only the OAT modules. We train the model at learning rate 0.0001 with batch size 4. The decoder uses four OAT layers. We empirically selected the loss weights on an independent validation set. The loss weights $\lambda_{1}$, $\lambda_{\mathrm{p}}$, $\lambda_{\mathrm{m}}$, $\lambda_{\mathrm{g}}$, and $\lambda_{\mathrm{s}}$ are set to $0.92$, $1.0$, $20.0$, $0.04$, and $0.04$, respectively. We report a sensitivity analysis of the loss weights in Appendix~\ref{app:loss_weight_sensitivity}. The parameter $\rho_{occ}$ is set to 0.06.

\vspace{-5.7pt}
\noindent\textbf{Evaluation Metrics. }
We evaluate visual quality using PSNR~\citep{huynh2008scope}, SSIM~\citep{wang2004image}, FID~\citep{heusel2017gans}, and FVD~\citep{unterthiner2018towards}. Perceptual and identity consistency are measured using LPIPS~\citep{zhang2018unreasonable} and CSIM~\citep{deng2019arcface}. Audio-visual synchronization is evaluated using LSE-C, LSE-D~\citep{prajwal2020wav2lip}, and mouth landmark distance (LMD)~\citep{guan2023stylesync}. In addition, we introduce OCC-E to evaluate occluder preservation. OCC-E is defined as:
\begin{equation}
\mathrm{OCC\mbox{-}E}
=
\frac{
\left\|
M_{\mathrm{occ}} \odot
\left(\hat{I}-I_{\mathrm{gt}}\right)
\right\|_2
}{
\sqrt{\|M_{\mathrm{occ}}\|_1}
},
\end{equation}
where $\hat I,I_{\mathrm{gt}}\in[0,255]^{H\times W\times3}$ and $M_{\mathrm{occ}}$ is broadcast across RGB channels. Lower OCC-E indicates better occluder reconstruction.

\vspace{-4.7pt}
\subsection{Comparison with State-of-the-Art Methods}
\vspace{-4.7pt}
We compare OR-Talk with several state-of-the-art lip synchronization methods, including Wav2Lip~\citep{prajwal2020wav2lip}, DINet~\citep{zhang2023dinet}, IP-LAP~\citep{zhong2023identity}, MuseTalk~\citep{zhang2024musetalk}, VideoReTalking~\citep{cheng2022videoretalking}, LatentSync~\citep{li2024latentsync}, X-Dub~\citep{he2025inpainting} and KeySync~\citep{casademunt2025keysync}. 
Quantitative results on HDTF, LRS2 and VoxCeleb2 are presented in Table~\ref{tab:comparison}.

In terms of visual quality, OR-Talk achieves the best PSNR, SSIM, FID, and FVD across all three datasets, outperforming the strongest baseline in overall visual quality. OR-Talk also achieves the lowest LPIPS while maintaining competitive CSIM scores, indicating strong perceptual similarity and identity preservation. In terms of lip synchronization, OR-Talk achieves the lowest LMD on all three datasets, the best LSE-C on LRS2, and the lowest LSE-D on VoxCeleb2. Overall, OR-Talk provides a strong balance among visual quality, identity consistency and audio-visual synchronization. Qualitative comparisons are provided in Appendix~\ref{sec:qualitative_comparison_generation}.

\begin{table*}[t]
\centering
\setlength{\abovecaptionskip}{1pt}
\begingroup
\caption{
Quantitative comparison on HDTF, LRS2, and VoxCeleb2. The best results are shown in \textbf{bold},
and the second-best results are \underline{underlined}}.

\label{tab:comparison}
\resizebox{\textwidth}{!}{
\begin{tabular}{l l c c c c c c c c c}
\toprule
\multirow{2}{*}{Test Set}
& \multirow{2}{*}{Method}
& \multicolumn{4}{c}{Visual Quality}
& \multicolumn{2}{c}{Persona}
& \multicolumn{3}{c}{Lip Sync} \\
\cmidrule(lr){3-6}
\cmidrule(lr){7-8}
\cmidrule(lr){9-11}
&
& PSNR$\uparrow$
& SSIM$\uparrow$
& FID$\downarrow$
& FVD$\downarrow$
& LPIPS$\downarrow$
& CSIM$\uparrow$
& LSE-C$\uparrow$
& LSE-D$\downarrow$
& LMD$\downarrow$ \\
\midrule

\multirow{9}{*}{HDTF}

& Wav2Lip
& 21.93 & 0.78 & 14.77 & 129.22 & 0.18 & 0.84 & 8.80 & 6.91 & 2.66 \\
& DINet
& 26.09 & 0.87 & 9.72 & 89.54 & 0.10 & 0.89 & 8.05 & 7.02 & 1.69 \\
& IP-LAP
& 28.28 & 0.90 & 10.25 & 68.28 & 0.09 & \underline{0.96} & 8.60 & 6.36 & \underline{1.25} \\
& MuseTalk
& 25.57 & 0.86 & 9.69 & 123.90 & 0.12 & 0.89 & 8.06 & 7.00 & 1.65 \\
& VideoReTalking
& 24.27 & 0.83 & 10.79 & 106.58 & 0.14 & 0.88 & 8.54 & 6.56 & 2.48 \\
& LatentSync
& \underline{29.51} & \underline{0.91} & \underline{5.91} & \underline{60.64} & \underline{0.08} & 0.94 & \textbf{9.38} & \textbf{5.72} & 1.30 \\
& X-Dub
& 24.61 & 0.84 & 13.02 & 143.11 & 0.14 & 0.89 & 8.18 & 7.44 & 1.92 \\
& KeySync
& 26.50 & 0.86 & 15.92 & 79.11 & 0.11 & 0.90 & 8.24 & 6.95 & 1.51 \\
& OR-Talk
& \textbf{30.85} & \textbf{0.94} & \textbf{4.05} & \textbf{28.22} & \textbf{0.05} & \textbf{0.97} & \underline{9.20} & \underline{5.91} & \textbf{0.99} \\

\midrule

\multirow{9}{*}{LRS2}
& Wav2Lip
& 21.85 & 0.79 & 35.75 & 255.26 & 0.19 & 0.77 & \underline{7.83} & 6.04 & 4.26 \\
& DINet
& 23.22 & 0.83 & 43.50 & 481.90 & 0.20 & 0.67 & 4.94 & 6.95 & 4.85 \\
& IP-LAP
& 26.51 & 0.87 & 42.87 & 302.45 & 0.16 & \underline{0.86} & 5.51 & 5.72 & 3.66 \\
& MuseTalk
& 22.32 & 0.80 & 45.84 & 467.10 & 0.20 & 0.68 & 5.45 & 7.33 & 4.85 \\
& VideoReTalking
& 24.26 & 0.84 & 40.22 & 228.66 & 0.16 & 0.81 & 7.29 & 6.10 & 4.62 \\
& LatentSync
& \underline{28.46} & \underline{0.91} & \underline{23.83} & \underline{189.61} & \underline{0.12} & 0.84 & 7.59 & \underline{5.64} & \underline{2.76} \\
& X-Dub
& 24.96 & 0.86 & 33.38 & 258.19 & 0.17 & 0.81 & 7.64 & 6.85 & 3.37 \\
& KeySync
& 24.00 & 0.83 & 32.52 & 262.75 & 0.18 & 0.82 & 7.12 & 6.94 & 3.36 \\
& OR-Talk
& \textbf{30.73} & \textbf{0.93} & \textbf{18.75} & \textbf{96.17} & \textbf{0.09} & \textbf{0.91} & \textbf{7.88} & \textbf{5.49} & \textbf{2.04} \\

\midrule

\multirow{9}{*}{VoxCeleb2}
& Wav2Lip
& 21.54 & 0.77 & 29.63 & 244.31 & 0.17 & 0.73 & \textbf{8.90} & 6.78 & 4.09 \\
& DINet
& 23.37 & 0.83 & 32.55 & 323.48 & 0.15 & 0.69 & 6.40 & 8.16 & 3.99 \\
& IP-LAP
& 26.84 & 0.88 & 23.10 & 196.47 & 0.11 & \textbf{0.89} & 7.02 & 7.65 & 2.87 \\
& MuseTalk
& 21.73 & 0.79 & 39.87 & 384.54 & 0.18 & 0.66 & 6.91 & 7.92 & 4.59 \\
& VideoReTalking
& 24.16 & 0.84 & 23.78 & 199.99 & 0.13 & 0.85 & 8.59 & 6.65 & 3.63 \\
& LatentSync
& \underline{27.77} & \underline{0.90} & \underline{18.33} & \underline{143.74} & \underline{0.10} & 0.85 & 8.33 & \underline{6.51} & \underline{2.66} \\
& X-Dub
& 23.26 & 0.83 & 28.92 & 238.09 & 0.18 & 0.74 & 7.61 & 8.01 & 3.78 \\
& KeySync
& 23.23 & 0.82 & 35.58 & 182.30 & 0.15 & 0.80 & 8.17 & 7.06 & 3.08 \\
& OR-Talk
& \textbf{30.11} & \textbf{0.93} & \textbf{13.24} & \textbf{94.08} & \textbf{0.07} & \underline{0.88} & \underline{8.81} & \textbf{6.20} & \textbf{2.05} \\

\bottomrule
\end{tabular}
}
\endgroup
\end{table*}
\begin{table*}[t]
\centering
\setlength{\abovecaptionskip}{1pt}
\caption{
Quantitative comparison of cross-identity generation on CelebV-HQ. The best results are shown in \textbf{bold},
and the second-best results are \underline{underlined}}.

\label{tab:cross_id_celebvhq}

\resizebox{0.88\textwidth}{!}{
\begin{tabular}{l c c c c c c c c c}
\toprule

\multirow{2}{*}{Method}
& \multicolumn{4}{c}{Visual Quality}
& \multicolumn{2}{c}{Persona}
& \multicolumn{3}{c}{Lip Sync} \\

\cmidrule(lr){2-5}
\cmidrule(lr){6-7}
\cmidrule(lr){8-10}

& PSNR$\uparrow$
& SSIM$\uparrow$
& FID$\downarrow$
& FVD$\downarrow$
& LPIPS$\downarrow$
& CSIM$\uparrow$
& LSE-C$\uparrow$
& LSE-D$\downarrow$
& LMD$\downarrow$ \\

\midrule

Wav2Lip
& 21.63 & 0.74 & 34.56 & 183.46 & 0.20
& 0.78 & 6.46 & 7.63 & 3.14 \\

DINet
& 23.60 & 0.81 & 24.15 & 255.81 & 0.14
& 0.75 & 4.23 & 9.29 & 3.34 \\

IP-LAP
& 21.45 & 0.75 & 38.87 & 232.00 & 0.17
& 0.85 & 3.53 & 9.58 & 4.77 \\

MuseTalk
& 21.41 & 0.74 & 39.13 & 286.13 & 0.19
& 0.69 & 4.63 & 8.82 & 3.45 \\

VideoReTalking
& 24.17 & 0.80 & 22.67 & 118.77 & 0.15
& 0.86 & \underline{6.84} & \underline{7.05} & 3.00 \\

LatentSync
& \underline{27.46} & \underline{0.87} & \underline{13.71} & \underline{96.05} & \underline{0.10}
& \textbf{0.89} & 5.83 & 7.53 & \underline{1.80} \\

X-Dub
& 24.02 & 0.82 & 24.09 & 148.45 & 0.15
& 0.86 & 5.86 & 8.27 & 2.08 \\

KeySync
& 24.90 & 0.82 & 30.69 & 100.70 & 0.13
& 0.83 & 6.34 & 7.62 & 2.26 \\

OR-Talk
& \textbf{29.49} & \textbf{0.92} & \textbf{10.53} & \textbf{62.92} & \textbf{0.07}
& \underline{0.88} & \textbf{6.85} & \textbf{6.75} & \textbf{1.46} \\

\bottomrule
\end{tabular}
}

\end{table*}

We further evaluate cross-identity generalization on CelebV-HQ with results reported in Table~\ref{tab:cross_id_celebvhq}. OR-Talk achieves 29.49 PSNR, 0.92 SSIM, 10.53 FID, and 62.92 FVD. It also achieves the lowest LMD (1.46) and the best LSE-C (6.85) and LSE-D (6.75). Its CSIM (0.88) is slightly lower than LatentSync (0.89) but remains higher than the scores achieved by most other methods. 

\vspace{-4.7pt}
\subsection{Evaluation under Different Mouth Occlusion Ratios}
\vspace{-4.7pt}
We evaluate occlusion robustness using a benchmark with three mouth occlusion levels, covering 0\%, 0--50\%, and 50--100\% of the mouth region. The 0\% group contains no mouth occlusion but may include occluders elsewhere on the face. Table~\ref{tab:occlusion_results} reports the quantitative results. OR-Talk achieves the best performance across all reported metrics. As mouth occlusion increases, most competing methods show worse FVD, LMD, and OCC-E scores, while OR-Talk maintains better performance across all evaluated occlusion levels. Under the most challenging 50--100\% mouth occlusion setting, OR-Talk achieves a PSNR of 31.01, SSIM of 0.95, FID of 17.63, FVD of 72.02, LMD of 2.12, and OCC-E of 4.83. Compared with X-Dub, OR-Talk improves PSNR by 6.65 dB and reduces FID, FVD, LMD, and OCC-E by 4.00, 164.97, 0.63, and 5.15, respectively. The lower OCC-E indicates more accurate reconstruction of the occluder, while the low LMD suggests that OR-Talk can still recover plausible mouth motion even when the mouth region is heavily occluded. 

Figure~\ref{fig:qual_occ} shows qualitative comparisons under facial occlusion. Most competing methods produce incomplete occluders or texture errors around the mouth. X-Dub preserves the occluders more completely, but their colors differ from those in the input. OR-Talk better preserves their structure and colors. We also evaluate OR-Talk on samples with natural occlusions from AIGC-LipSync~\citep{peng2025omnisync} with qualitative results provided in Appendix~\ref{sec:Evaluation_on_argc}.


\begin{table}[t]
\centering
\setlength{\abovecaptionskip}{1pt}
\caption{
Quantitative comparison under different mouth occlusion ratios. The best results are shown in \textbf{bold},
and the second-best results are \underline{underlined}}.

\label{tab:occlusion_results}
\resizebox{\textwidth}{!}{
\begin{tabular}{l c c c c c c c c c c c c c c c c c c c}
\toprule
\multirow{2}{*}{Method}
& \multicolumn{6}{c}{0\%}
& \multicolumn{6}{c}{0--50\%}
& \multicolumn{6}{c}{50--100\%} \\
\cmidrule(lr){2-7}
\cmidrule(lr){8-13}
\cmidrule(lr){14-19}
& PSNR$\uparrow$ & SSIM$\uparrow$ & FID$\downarrow$ & FVD$\downarrow$ & LMD$\downarrow$  & OCC-E$\downarrow$
& PSNR$\uparrow$ & SSIM$\uparrow$ & FID$\downarrow$ & FVD$\downarrow$ & LMD$\downarrow$  & OCC-E$\downarrow$
& PSNR$\uparrow$ & SSIM$\uparrow$ & FID$\downarrow$ & FVD$\downarrow$ & LMD$\downarrow$  & OCC-E$\downarrow$ \\
\midrule

Wav2Lip
& 17.08 & 0.67 & 48.43 & 387.58 & 3.34 & 38.07
& 14.95 & 0.57 & 94.49 & 783.42 & 5.85 & 40.39
& 14.60 & 0.54 & 111.58 & 997.12 & 8.81 & 39.59 \\

DINet
& 22.54 & 0.81 & 31.86 & 206.13 & 2.87 & 19.49
& 17.33 & 0.69 & 81.30 & 672.89 & 6.66 & 34.09
& 16.31 & 0.66 & 97.26 & 754.45 & 8.70 & 36.55 \\

IP-LAP
& 23.78 & 0.84 & 33.29 & 320.41 & 2.07 & 21.57
&  22.10 & 0.79 & 56.37 & 382.76 & 3.85 & 19.41
& 21.66 & 0.78 & 67.24 & 524.49 & 5.34 & 20.12 \\

VideoReTalking
& 15.08 & 0.58 & 58.58 & 747.57 & 6.57  & 30.00
& 14.42 & 0.54 & 92.33 & 1161.50 & 8.04  & 29.21
& 15.32 & 0.60 & 98.29 & 1101.34 & 7.82  & 25.41 \\

MuseTalk
& 24.29 & 0.84 & 24.81 & \underline{112.40} & 1.83 & 11.98
& 22.01 & 0.78 & 56.94 & 240.99 & 3.25 & 13.50
& 21.95 & 0.77 & 69.48 & 345.79 & 4.37 & 13.72 \\

LatentSync
& \underline{24.66} & \underline{0.86} & 28.95 & 117.35 & \underline{1.76} & 15.81
& 20.37 & 0.77 & 63.44 & 356.29 & 3.88 & 19.98
& 19.71 & 0.75 & 79.42 & 601.01 & 6.53 & 20.67 \\

X-Dub
& 24.04 & 0.82 & \underline{19.50} & 190.13 & 2.19 & \underline{8.57}
& \underline{23.86} & \underline{0.82} & \underline{23.33} & \underline{218.01} & \underline{2.20} & \underline{9.75}
& \underline{24.36} & \underline{0.83} & \underline{21.63} & \underline{236.99} & \underline{2.75} & \underline{9.98} \\

KeySync
& 23.34 & 0.84 & 31.84 & 286.69 & 2.03 & 14.04
& 21.91 & 0.80 & 54.27 & 373.87 & 4.02 & 15.57
& 22.11 & 0.81 & 59.85 & 370.48 & 5.35 & 13.40 \\

OR-Talk
& \textbf{27.74} & \textbf{0.91} & \textbf{14.27} & \textbf{84.41} & \textbf{1.56} & \textbf{6.72}
& \textbf{28.97} & \textbf{0.93} & \textbf{18.26} & \textbf{104.76} & \textbf{2.18} & \textbf{5.15}
& \textbf{31.01} & \textbf{0.95} & \textbf{17.63} & \textbf{72.02} & \textbf{2.12} & \textbf{4.83} \\

\bottomrule
\end{tabular}
}
\end{table}
\newcommand{\occimg}[1]{%
    \scalebox{1}[0.9]{%
        \includegraphics[width=0.09\textwidth]{#1}%
    }%
}

\begin{figure}[t]
\centering

\begin{minipage}{0.09\textwidth}
\centering
\tiny{GT w/o OCC}
\end{minipage}%
\begin{minipage}{0.09\textwidth}
\centering
\tiny{Wav2Lip}
\end{minipage}%
\begin{minipage}{0.09\textwidth}
\centering
\tiny{DINet}
\end{minipage}%
\begin{minipage}{0.09\textwidth}
\centering
\tiny{IP-LAP}
\end{minipage}%
\begin{minipage}{0.09\textwidth}
\centering
\tiny{MuseTalk}
\end{minipage}%
\begin{minipage}{0.09\textwidth}
\centering
\tiny{VideoReTalking}
\end{minipage}%
\begin{minipage}{0.09\textwidth}
\centering
\tiny{LatentSync}
\end{minipage}%
\begin{minipage}{0.09\textwidth}
\centering
\tiny{X-Dub}
\end{minipage}%
\begin{minipage}{0.09\textwidth}
\centering
\tiny{KeySync}
\end{minipage}%
\begin{minipage}{0.09\textwidth}
\centering
\tiny{OR-Talk}
\end{minipage}%
\begin{minipage}{0.09\textwidth}
\centering
\tiny{Input Video}
\end{minipage}%

\vspace{2pt}

\occimg{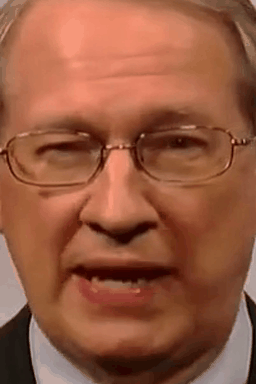}%
\occimg{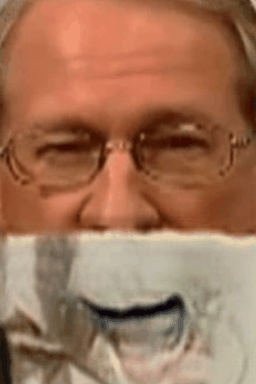}%
\occimg{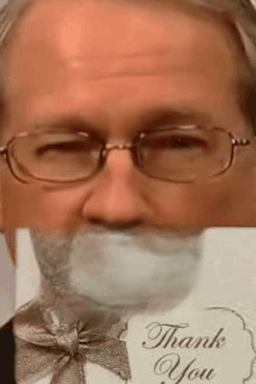}%
\occimg{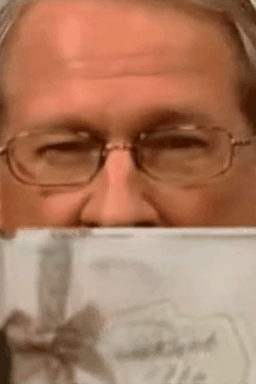}%
\occimg{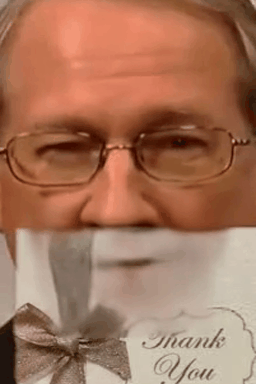}%
\occimg{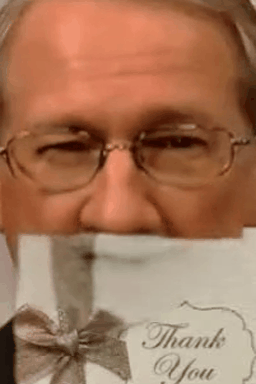}%
\occimg{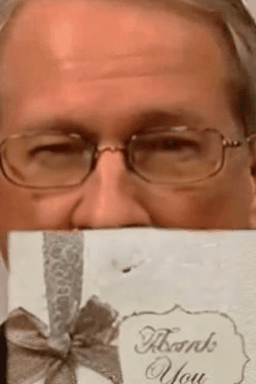}%
\occimg{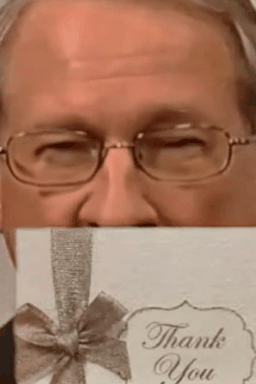}%
\occimg{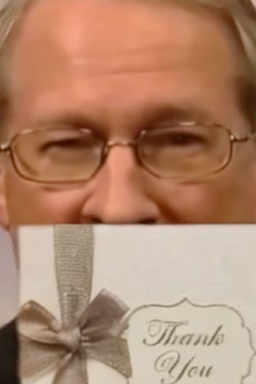}%
\occimg{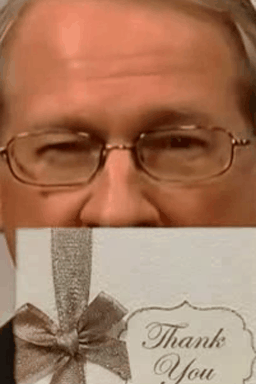}%
\occimg{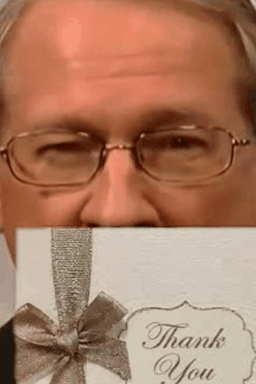}%

\vspace{2pt}

\occimg{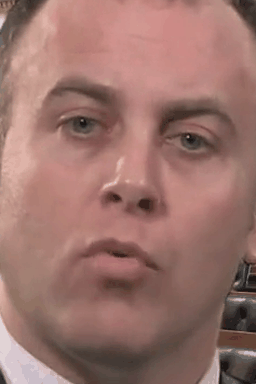}%
\occimg{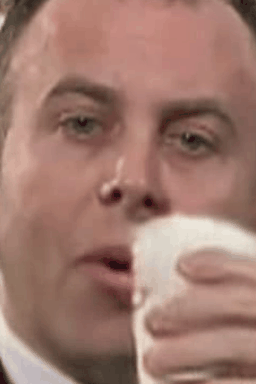}%
\occimg{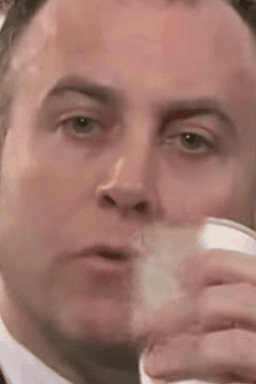}%
\occimg{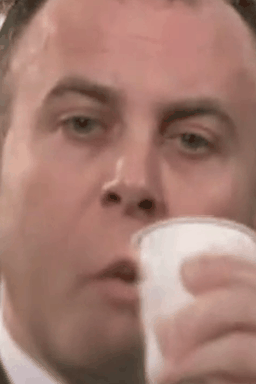}%
\occimg{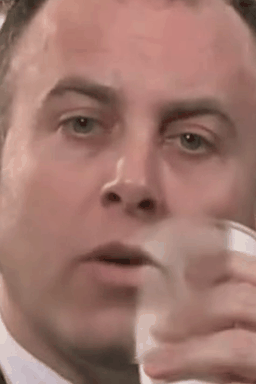}%
\occimg{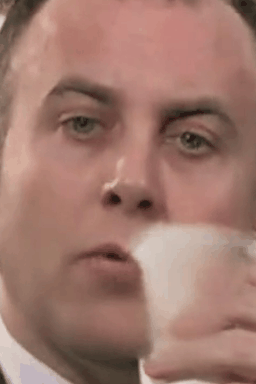}%
\occimg{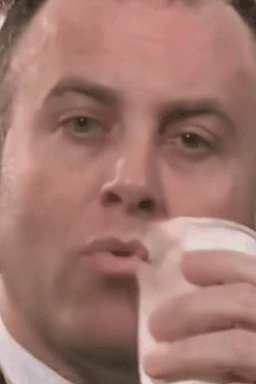}%
\occimg{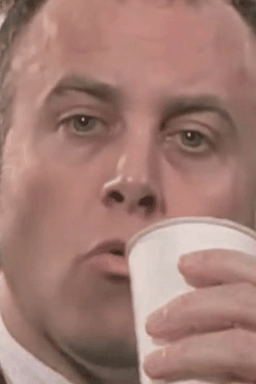}%
\occimg{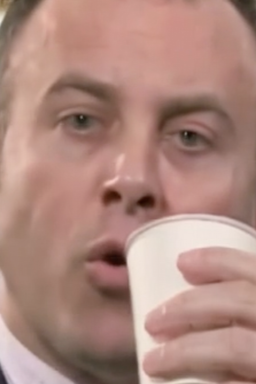}%
\occimg{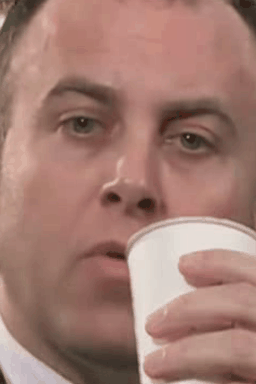}%
\occimg{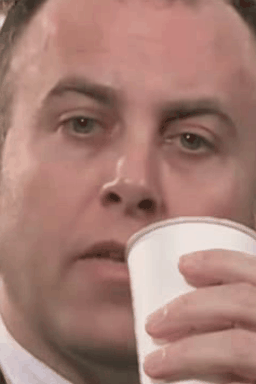}%

\vspace{2pt}

\occimg{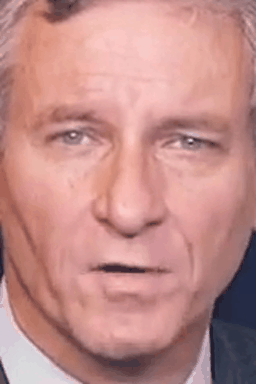}%
\occimg{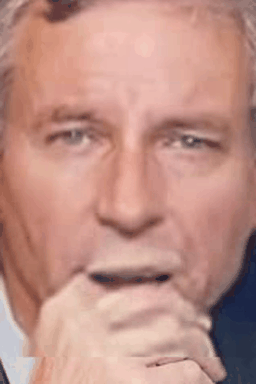}%
\occimg{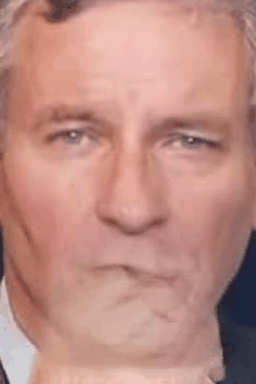}%
\occimg{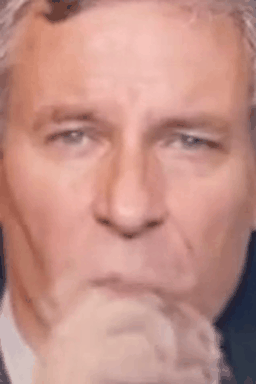}%
\occimg{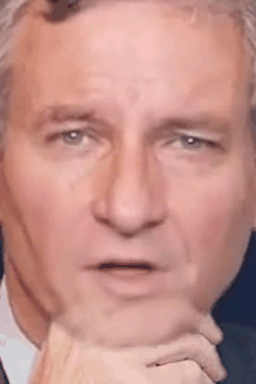}%
\occimg{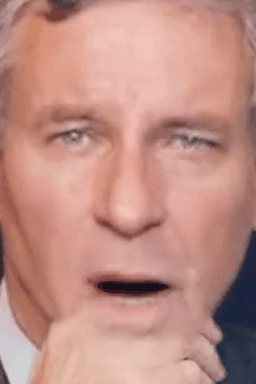}%
\occimg{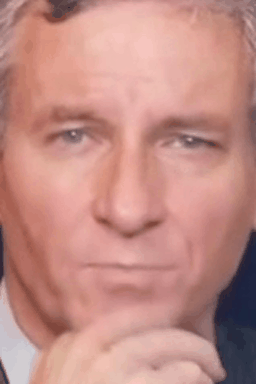}%
\occimg{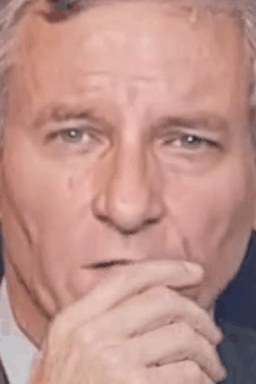}%
\occimg{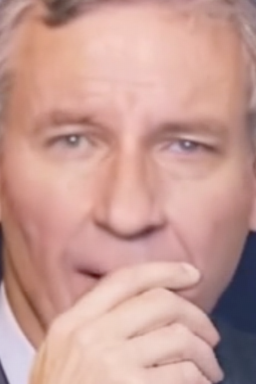}%
\occimg{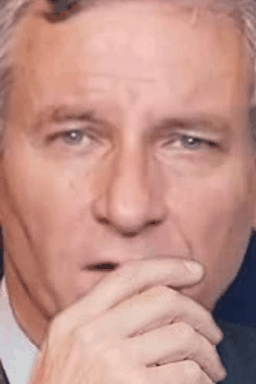}%
\occimg{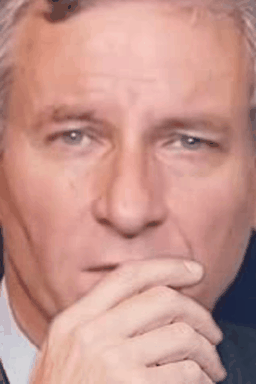}%

\vspace{2pt}

\occimg{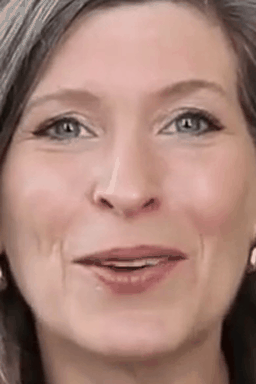}%
\occimg{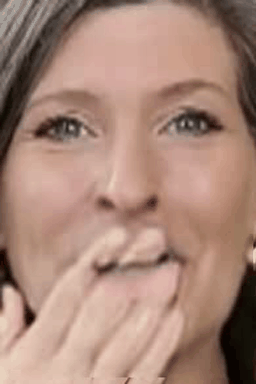}%
\occimg{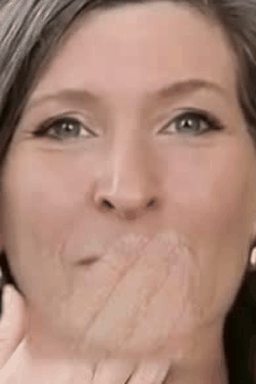}%
\occimg{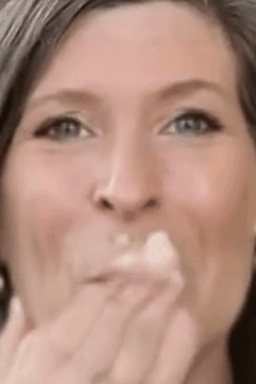}%
\occimg{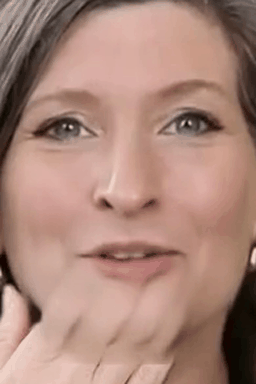}%
\occimg{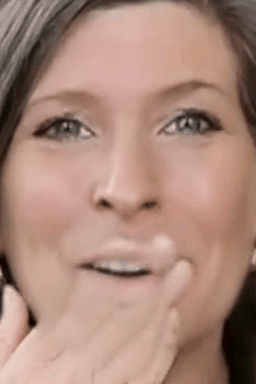}%
\occimg{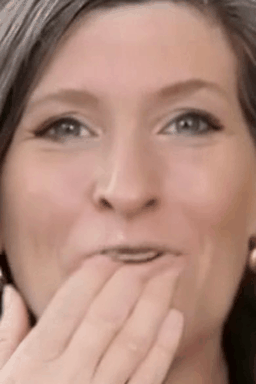}%
\occimg{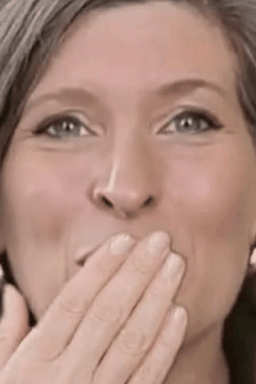}%
\occimg{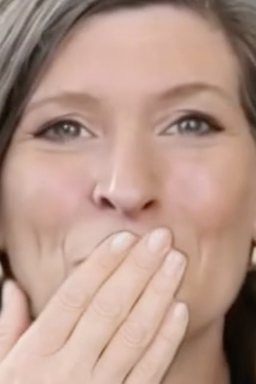}%
\occimg{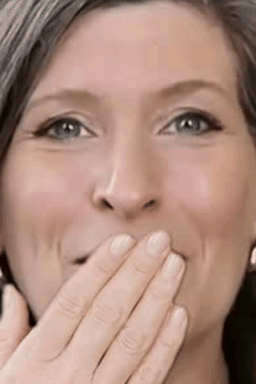}%
\occimg{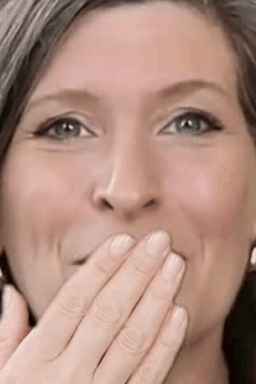}%

\vspace{2pt}

\occimg{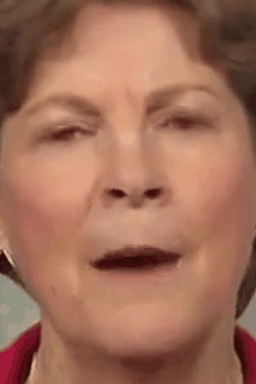}%
\occimg{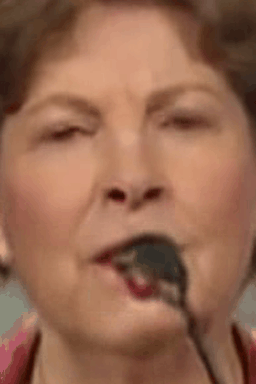}%
\occimg{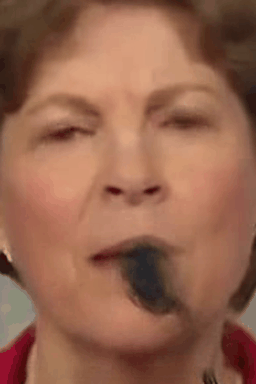}%
\occimg{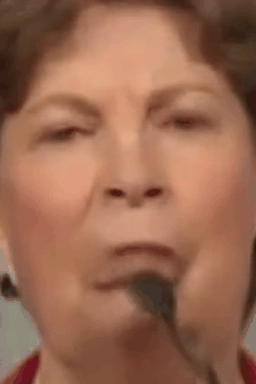}%
\occimg{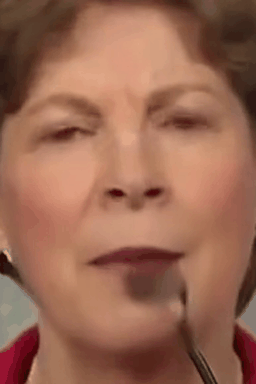}%
\occimg{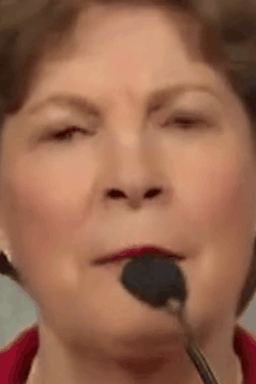}%
\occimg{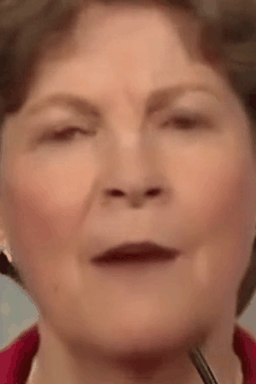}%
\occimg{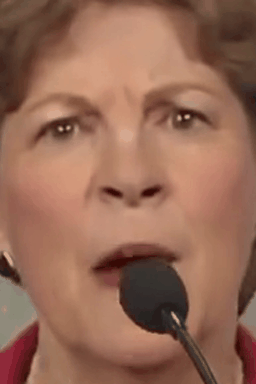}%
\occimg{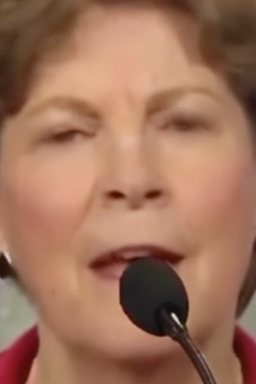}%
\occimg{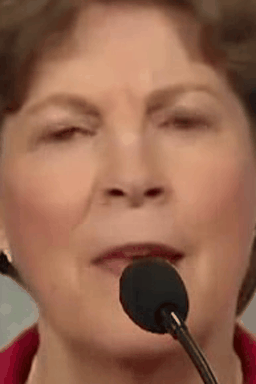}%
\occimg{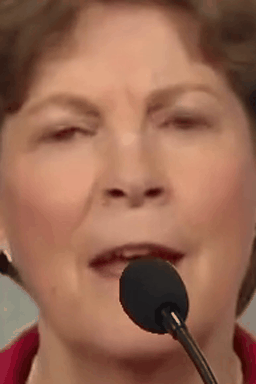}%

\vspace{-5.7pt}
\caption{
Qualitative comparison under facial occlusions.
}
\label{fig:qual_occ}

\end{figure}

\subsection{Evaluation on Real-World Occlusions}
We further evaluate OR-Talk on a collected dataset of 10 real-world videos comprising 2017 frames, approximately 66.73\% of which contain facial occlusions. We manually annotate the occluder masks for computing OCC-E. As shown in the Table~\ref{tab:real_world_occlusions}, OR-Talk achieves the lowest FID, FVD, and OCC-E among the compared methods, with scores of 7.42, 40.30, and 6.36, respectively. These results demonstrate its effectiveness in preserving foreground occluders and maintaining visual quality under real-world occlusions.

\begin{table}[t]
\centering
\caption{
Quantitative comparison on real-world videos with facial
occlusions. The best results are shown in \textbf{bold},
and the second-best results are \underline{underlined}.}
\label{tab:real_world_occlusions}
\small
\setlength{\tabcolsep}{6pt}
\renewcommand{\arraystretch}{1.1}
\begin{tabular}{lccc}
\toprule
Method & FID$\downarrow$ & FVD$\downarrow$ & OCC-E$\downarrow$ \\
\midrule
Wav2Lip        & 18.39 & 226.87 & 43.74 \\
DINet          & 19.52 & 272.87 & 21.70 \\
IP-LAP         & 14.74 & 112.91 & 20.00 \\
MuseTalk       & 14.89 & 263.88 & 15.49 \\
VideoReTalking & 11.79 & 89.50  & 9.91 \\
LatentSync     & 17.96 & 178.99 & 25.27 \\
X-Dub          & 12.91 & 84.63  & 15.28 \\
KeySync        & 15.70 & 128.56 & 12.32 \\
\midrule
OR-Talk        & \textbf{7.42} & \textbf{40.30} & \textbf{6.36} \\
\bottomrule
\end{tabular}
\end{table}

\subsection{Ablation Study}
\vspace{-4.7pt}
\label{ablation_study}
\subsubsection{Analysis of Identity, Pose, and Audio Control}
\begin{figure}[t] \centering
\begin{subfigure}[t]{0.4\textwidth} \centering
    \setlength{\tabcolsep}{1.5pt}
    \renewcommand{\arraystretch}{1.0}
    \resizebox{\linewidth}{!}{%
    \begin{tabular}{cccc}
        {\tiny Head Pose} &
        {\scriptsize Identity} &
        {\scriptsize Audio} &
        {\scriptsize Predicted} \\
        \scalebox{1}[1.1]{\includegraphics[width=0.2\textwidth]{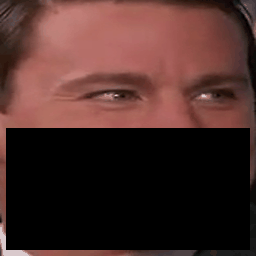}} &
        \scalebox{1}[1.1]{\includegraphics[width=0.2\textwidth]{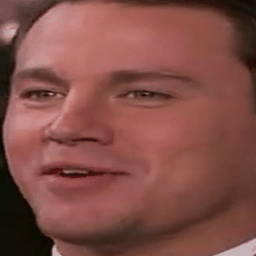}} &
        \scalebox{1}[1.1]{\includegraphics[width=0.2\textwidth]{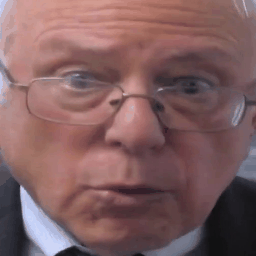}} &
        \scalebox{1}[1.1]{\includegraphics[width=0.2\textwidth]{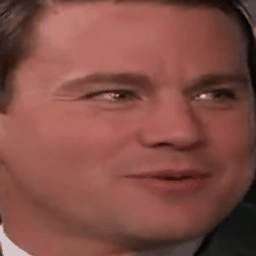}} \\[0pt]
        \scalebox{1}[1.1]{\includegraphics[width=0.2\textwidth]{images/disentagle/output_a1_a2/face_masked.png}} &
        \scalebox{1}[1.1]{\includegraphics[width=0.2\textwidth]{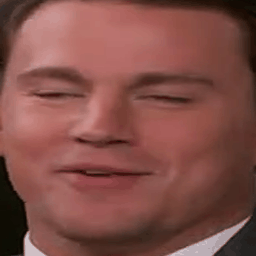}} &
        \scalebox{1}[1.1]{\includegraphics[width=0.2\textwidth]{images/disentagle/output_a1_a2/source_w_e_ll.png}} &
        \scalebox{1}[1.1]{\includegraphics[width=0.2\textwidth]{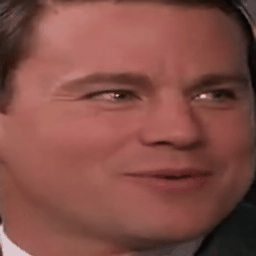}} \\[0pt]
        \scalebox{1}[1.1]{\includegraphics[width=0.2\textwidth]{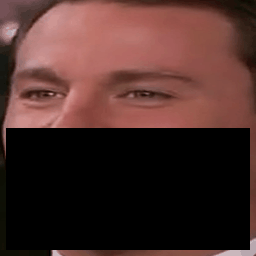}} &
        \scalebox{1}[1.1]{\includegraphics[width=0.2\textwidth]{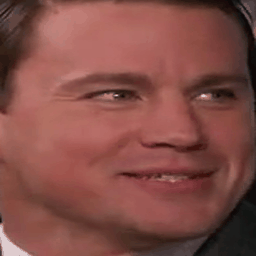}} &
        \scalebox{1}[1.1]{\includegraphics[width=0.2\textwidth]{images/disentagle/output_a1_a2/source_w_e_ll.png}} &
        \scalebox{1}[1.1]{\includegraphics[width=0.2\textwidth]{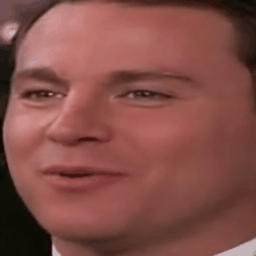}} \\[0pt]
        \scalebox{1}[1.1]{\includegraphics[width=0.2\textwidth]{images/disentagle/output_a1_a2/face_masked.png}} &
        \scalebox{1}[1.1]{\includegraphics[width=0.2\textwidth]{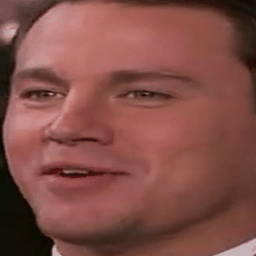}} &
        \scalebox{1}[1.1]{\includegraphics[width=0.2\textwidth]{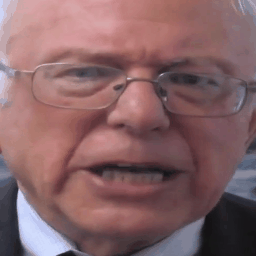}} &
        \scalebox{1}[1.1]{\includegraphics[width=0.2\textwidth]{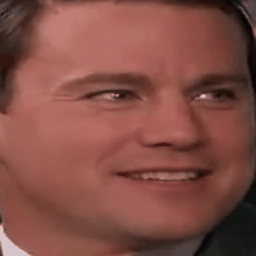}} \\
    \end{tabular}
    }
    \vspace{-6.7pt}
    \caption{Identity-pose-audio factorized control.}
    \label{fig:disentangle_ablation}
\end{subfigure}
\begin{subfigure}[t]{0.4\textwidth} \centering
    \setlength{\tabcolsep}{1.5pt}
    \renewcommand{\arraystretch}{1.0}
    \resizebox{\linewidth}{!}{%
    \begin{tabular}{ccccc}
        {\scriptsize Identity} &
        {\scriptsize OAT Off} &
        {\scriptsize OAT On} &
        {\scriptsize Heatmap}  \\
        \scalebox{1}[0.734]{\includegraphics[width=0.2\textwidth]{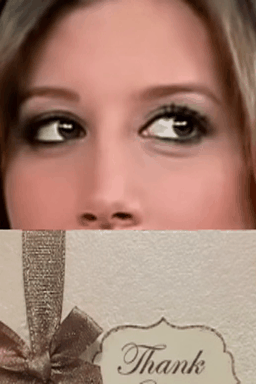}} &
        \scalebox{1}[0.734]{\includegraphics[width=0.2\textwidth]{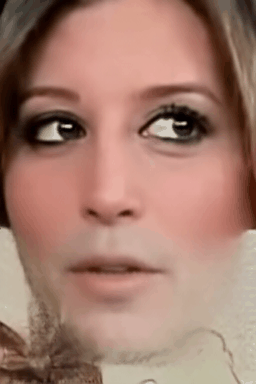}} &
        \scalebox{1}[0.734]{\includegraphics[width=0.2\textwidth]{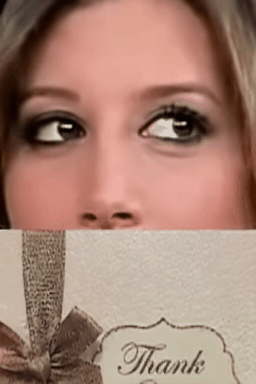}} &
        \scalebox{1}[0.734]{\includegraphics[width=0.2\textwidth]{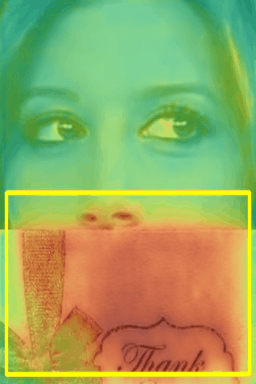}} \\[0pt]
        \scalebox{1}[0.734]{\includegraphics[width=0.2\textwidth]{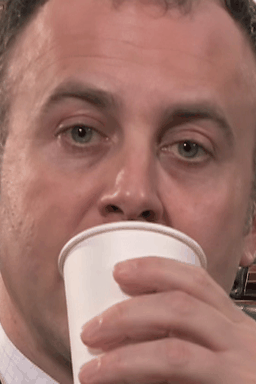}} &
        \scalebox{1}[0.734]{\includegraphics[width=0.2\textwidth]{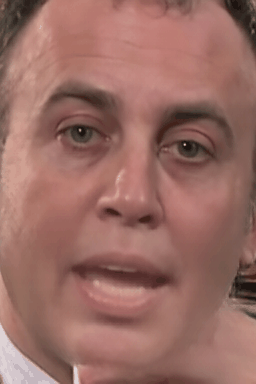}} &
        \scalebox{1}[0.734]{\includegraphics[width=0.2\textwidth]{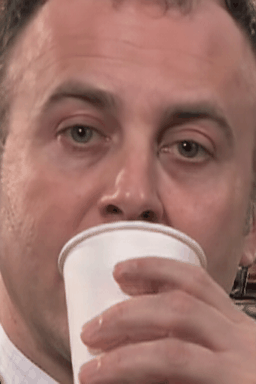}} &
        \scalebox{1}[0.734]{\includegraphics[width=0.2\textwidth]{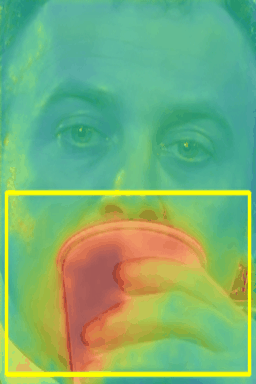}} \\[0pt]
        \scalebox{1}[0.734]{\includegraphics[width=0.2\textwidth]{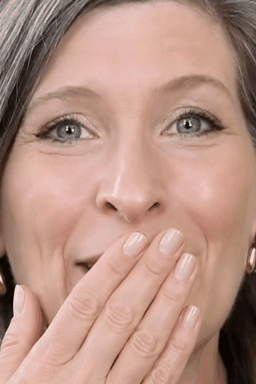}} &
        \scalebox{1}[0.734]{\includegraphics[width=0.2\textwidth]{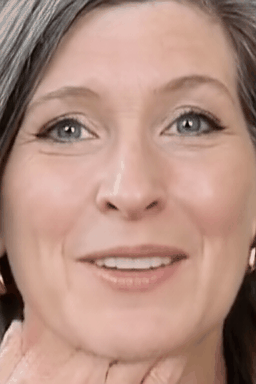}} &
        \scalebox{1}[0.734]{\includegraphics[width=0.2\textwidth]{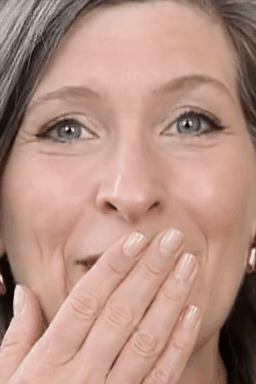}} &
        \scalebox{1}[0.734]{\includegraphics[width=0.2\textwidth]{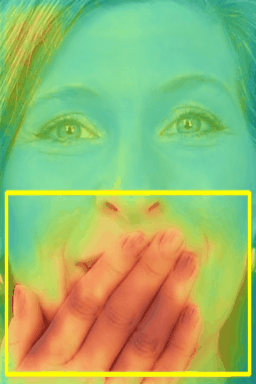}} \\[0pt]
        \scalebox{1}[0.734]{\includegraphics[width=0.2\textwidth]{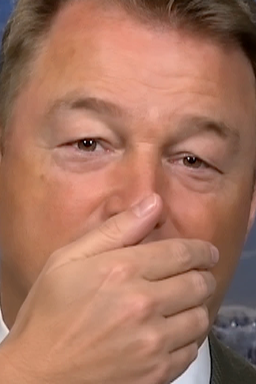}} &
        \scalebox{1}[0.734]{\includegraphics[width=0.2\textwidth]{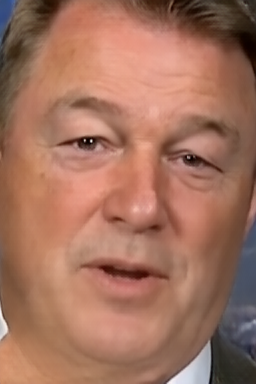}} &
        \scalebox{1}[0.734]{\includegraphics[width=0.2\textwidth]{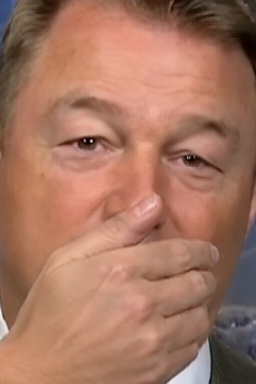}} &
        \scalebox{1}[0.734]{\includegraphics[width=0.2\textwidth]{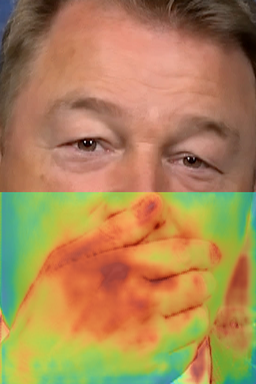}} \\
    \end{tabular}
    }
    \vspace{-6.7pt}
    \caption{OAT heatmap and occlusion recovery.}
    \label{fig:mdaf_ablation}
\end{subfigure}
\vspace{-5.7pt}
\caption{Qualitative ablation studies. (a) Analysis of identity, pose, and audio control. (b) Visualization of the OAT heatmap and its effectiveness in occlusion recovery.}
\label{fig:qualitative_ablation}
\end{figure}

\vspace{-4.7pt}
To examine whether OR-Talk provides independent control over identity, head pose, and audio-driven mouth shape, we vary each condition independently, as shown in Figure~\ref{fig:disentangle_ablation}. The first row shows the original configuration. In the second row, changing only the identity image leaves the head pose and mouth shape unchanged, suggesting that the identity branch mainly controls appearance. In the third row, swapping the head pose image and the identity image changes the head pose while preserving the identity and audio-driven mouth shape. In the fourth row, changing only the audio alters the mouth shape, whereas the identity and head pose remain stable. These results indicate that the three branches provide largely independent control over identity appearance, head pose, and mouth shape.

\vspace{-5.7pt}
\subsubsection{Effect of Occlusion Augmentation and Occlusion Adaptive Transport}
\vspace{-5.7pt}
We compare the full model with OR-Talk w/o Stage II, OR-Talk-J and OR-Talk w/o OAT. OR-Talk w/o Stage II uses the Stage I model without further training. This variant jointly removes pose-aligned paired data construction and occlusion augmentation, since the former provides the spatially aligned input pairs needed for the latter. The OR-Talk-J jointly trains the base generator and OAT with occlusion augmentation, using reference frames selected by the closest head pose. The OR-Talk w/o OAT retains Stage II occlusion augmentation but removes the OAT modules. We also train Wav2Lip256 and DINet-OneFrame with the same occlusion augmentation, denoted by Wav2Lip256$^{\dagger}$ and DINet-OneFrame$^{\dagger}$. Table~\ref{tab:occlusion_50_100} reports the results under 50--100\% mouth occlusion. OR-Talk-J performs worse than the full model across all six metrics, with FID increasing from 17.63 to 39.66 and LMD from 2.12 to 3.18. These results demonstrate the advantage of our two-stage training strategy with pose-aligned identity construction over this joint-training baseline.

For Wav2Lip256, FID decreases from 101.85 to 42.43 and OCC-E decreases from 26.43 to 10.64. For DINet-OneFrame, FID decreases from 93.44 to 31.84 and OCC-E decreases from 27.08 to 10.57. These results show that occlusion augmentation improves occluder preservation. Compared with the full OR-Talk, OR-Talk w/o Stage II shows lower performance across all metrics. In particular, FID increases from 17.63 to 90.26, while OCC-E increases from 4.83 to 27.14.

OR-Talk w/o OAT achieves competitive results, with FID 28.98 and OCC-E 7.20, but performs worse than the full OR-Talk model. Introducing OAT further reduces FID to 17.63 and OCC-E to 4.83, while also improving PSNR, SSIM, FVD, and LMD. These results show that occlusion augmentation improves occluder preservation, while OAT provides further gains in reconstruction quality.

\begin{table*}[t]
\centering
\setlength{\abovecaptionskip}{1pt}
\caption{Ablation study under 50\%--100\% Mouth Occlusion. The best results are shown in \textbf{bold},
and the second-best results are \underline{underlined}.}
\label{tab:occlusion_50_100}
\setlength{\tabcolsep}{8pt}
\renewcommand{\arraystretch}{1.15}
\begin{tabular}{lcccccc}
\toprule
Method
& PSNR$\uparrow$
& SSIM$\uparrow$
& FID$\downarrow$
& FVD$\downarrow$
& LMD$\downarrow$
& OCC-E$\downarrow$ \\
\midrule

Wav2Lip256
& 19.07 & 0.67 & 101.85 & 845.25 & 6.39 & 26.43 \\

DINet-OneFrame
& 18.72 & 0.70 & 93.44 & 1206.51& 8.36 & 27.08 \\


OR-Talk w/o Stage II
& 18.81 & 0.70 & 90.26 & 1045.53 & 6.91 & 27.14 \\

Wav2Lip256$^{\dagger}$
& 23.07
& 0.81
& 42.43
& 154.80
& 3.59
& 10.64 \\

DINet-OneFrame$^{\dagger}$
& 23.66
& \underline{0.91}
& 31.84
& 157.01
& 3.24
& 10.57 \\


OR-Talk-J
& \underline{27.81} & 0.88 & 39.66 & 176.74 & 3.18 &  \underline{5.21} \\

OR-Talk w/o OAT
& 26.19 & 0.87 & \underline{28.98} & \underline{139.63} & \underline{2.79} & 7.20 \\

OR-Talk
& \textbf{31.01} & \textbf{0.95} & \textbf{17.63} & \textbf{72.02} & \textbf{2.12} & \textbf{4.83} \\

\bottomrule
\end{tabular}
\end{table*}

\vspace{-4.7pt}
\subsubsection{Effect of Occlusion Adaptive Transport}
\vspace{-4.7pt}
To validate the effectiveness of OAT, we compare the generated results with and without OAT and visualize the corresponding feature heat maps, as shown in Figure~\ref{fig:mdaf_ablation}. Without OAT, the model largely relies on the audio-driven generation prior to fill the masked lower face region, causing the occluders to disappear or lose their original structure. With OAT enabled, appearance cues from the identity branch are selectively transported into the decoder, leading to substantially better preservation of the occluders. 

The heatmaps show that OAT responses are mainly concentrated on the occluder in the lower face region, with substantially weaker transport in visible facial areas. This suggests that OAT does not simply copy dense identity features, but selectively transfers appearance information where it is needed. As a result, the shape and texture of the occluders are better recovered, while the surrounding facial content remains largely preserved.


\subsection{User Study}
We conduct a pairwise human preference study with 25
participants using 25 test videos from
CelebV-Text~\citep{yu2023celebv}, including cases with
and without facial occlusions. Participants compare the
generated videos based on visual quality and audio--visual
synchronization, providing 750 preference judgments.
Method identities are hidden, and the left--right order
is randomized. OR-Talk is preferred over LatentSync in
70.4\% of comparisons, X-Dub in 59.2\%, and KeySync in
56.0\%. Study details and statistical analyses are provided
in Appendix~\ref{sec:user_study}.
\vspace{-4.7pt}
\section{Conclusion}
\vspace{-5.7pt}
We present OR-Talk for robust audio-driven lip synchronization under facial occlusion. By formulating occluder recovery as selective appearance transport, OAT preserves the appearance of occluders without disrupting audio-driven mouth shape. Pose-aligned identity conditions reduce mouth information leakage from the reference, while separate modeling of identity, head pose, and audio improves control over generation. Experiments show clear improvements in occluder reconstruction under severe occlusion while maintaining competitive visual quality and lip synchronization in nonoccluded settings, highlighting the effectiveness of selective appearance transport in balancing occluder preservation and audio-driven mouth control.

\bibliography{iclr2027_conference}
\bibliographystyle{iclr2027_conference}

\clearpage

\appendix
\section{Derivation of the Cross-Attention Transport}
\label{app:ot_derivation}

For clarity, we omit the spatial and layer indices. The local entropy regularized transport problem is formulated as:
\begin{equation}
\min_{\pi\in\Delta^R}
\sum_{r=1}^{R}\pi_rc_r
+
\varepsilon\sum_{r=1}^{R}\pi_r\log\pi_r.
\end{equation}
Introducing a Lagrange multiplier $\lambda$ for $\sum_r\pi_r=1$ gives:
\begin{equation}
\mathcal{J}(\pi,\lambda)
=
\sum_r\pi_rc_r
+
\varepsilon\sum_r\pi_r\log\pi_r
+
\lambda\left(\sum_r\pi_r-1\right).
\end{equation}
The stationary condition is $c_r+\varepsilon(\log\pi_r+1)+\lambda=0$,
which yields:
\begin{equation}
\pi_r
=
\frac{\exp(-c_r/\varepsilon)}
{\sum_{r'=1}^{R}\exp(-c_{r'}/\varepsilon)}.
\end{equation}
Substituting
$c_r=-q^\top k_r/\sqrt{d}$ gives:
\begin{equation}
\pi_r
=
\operatorname{Softmax}_{r}
\left(
\frac{q^\top k_r}{\varepsilon\sqrt{d}}
\right),
\end{equation}
which corresponds to the deformable cross-attention weights used in OAT.

\section{Detailed Training Objectives}
\label{app:training_objectives}

We provide the detailed definitions of the training objectives introduced in the main paper.

\paragraph{Reconstruction Loss.}
We adopt an $L_1$ reconstruction loss to enforce pixel-level consistency between the generated frame $\hat{I}$ and the ground truth frame $I_{\mathrm{gt}}$:
\begin{equation}
\mathcal{L}_{1}
=
\left\|
\hat{I}-I_{\mathrm{gt}}
\right\|_{1}.
\end{equation}

\paragraph{Perceptual Loss.}
To improve perceptual quality and alleviate over-smoothed textures, we employ a pretrained VGG network~\citep{simonyan2014very}, following existing works~\citep{siarohin2019first}. Let $\phi_j(\cdot)$ denote the feature map extracted from the $j$-th VGG layer. The full frame perceptual loss is defined as:
\begin{equation}
\mathcal{L}_{\mathrm{p}}
=
\sum_{j}
\left\|
\phi_j(\hat{I})
-
\phi_j(I_{\mathrm{gt}})
\right\|_{1}.
\end{equation}

Since the mouth region is particularly important for audio-driven lip synchronization, we further introduce a mouth-region perceptual loss as: 
\begin{equation}
\mathcal{L}_{\mathrm{m}}
=
\sum_{j}
\left\|
\phi_j\left(\mathcal{C}_{M}(\hat{I})\right)
-
\phi_j\left(\mathcal{C}_{M}(I_{\mathrm{gt}})\right)
\right\|_{1},
\end{equation}
where $\mathcal{C}_{M}(\cdot)$ denotes the operation that extracts the mouth region based on the mouth landmarks.

\paragraph{Adversarial Loss.}
We apply a perceptual quality discriminator $\Gamma$ to the generated and real faces to encourage sharper and more realistic details in the mouth region. We adopt the hinge adversarial loss~\citep{lim2017geometric} and apply spectral normalization~\citep{miyato2018spectral} to stabilize discriminator training. The discriminator objective is formulated as:
\begin{equation}
\mathcal{L}_{\Gamma}
=
\mathbb{E}_{I_{\mathrm{gt}}}
\left[
\max(0,1-\Gamma(I_{\mathrm{gt}}))
\right]
+
\mathbb{E}_{\hat{I}}
\left[
\max(0,1+\Gamma(\hat{I}))
\right].
\end{equation}
The corresponding generator adversarial loss is defined as:
\begin{equation}
\mathcal{L}_{\mathrm{g}}
=
-
\mathbb{E}_{\hat{I}}
\left[
\Gamma(\hat{I})
\right].
\end{equation}

\paragraph{SyncNet Loss.}
Following Wav2Lip~\citep{prajwal2020wav2lip}, we employ a pretrained SyncNet to enforce synchronization between the generated mouth motion and the input speech. The synchronization loss is defined as:
\begin{equation}
\mathcal{L}_{\mathrm{s}}
=
1-
\frac{
S_v(\hat{\mathbf{I}}_{t:t+T-1})^{\top}
S_a(A_{t:t+T-1})
}{
\left\|S_v(\hat{\mathbf{I}}_{t:t+T-1})\right\|_2
\left\|S_a(A_{t:t+T-1})\right\|_2
},
\end{equation}
where $S_v(\cdot)$ and $S_a(\cdot)$ denote the visual and audio encoders of SyncNet. Minimizing $\mathcal{L}_{\mathrm{s}}$ encourages the generated lip movements to remain synchronized with the phonetic content of the input audio.

\section{Occlusion Evaluation Dataset}
\label{sec:occlusion_evaluation_dataset}
\begin{figure}[t]
    \centering
    \begin{minipage}[t]{0.31\linewidth}
        \centering
        \includegraphics[width=\linewidth]{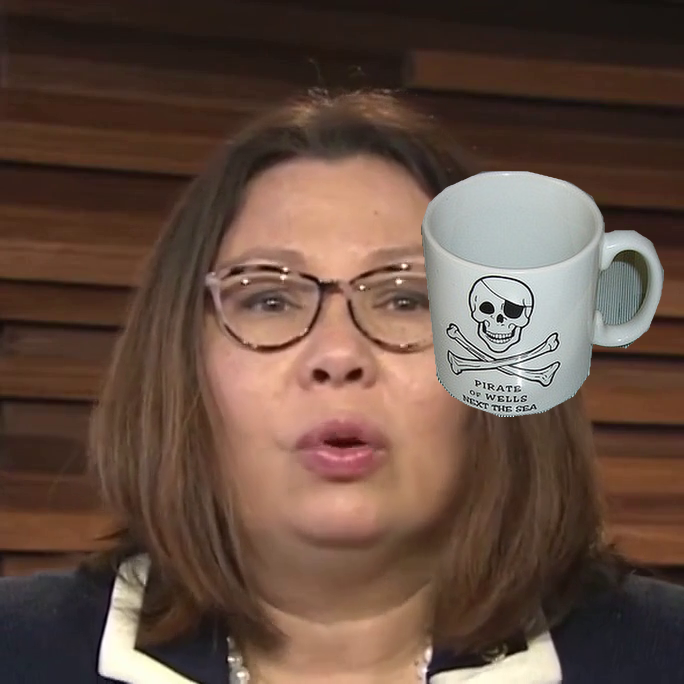}
        
        \small (a) 0\%
    \end{minipage}
    \hfill
    \begin{minipage}[t]{0.31\linewidth}
        \centering
        \includegraphics[width=\linewidth]{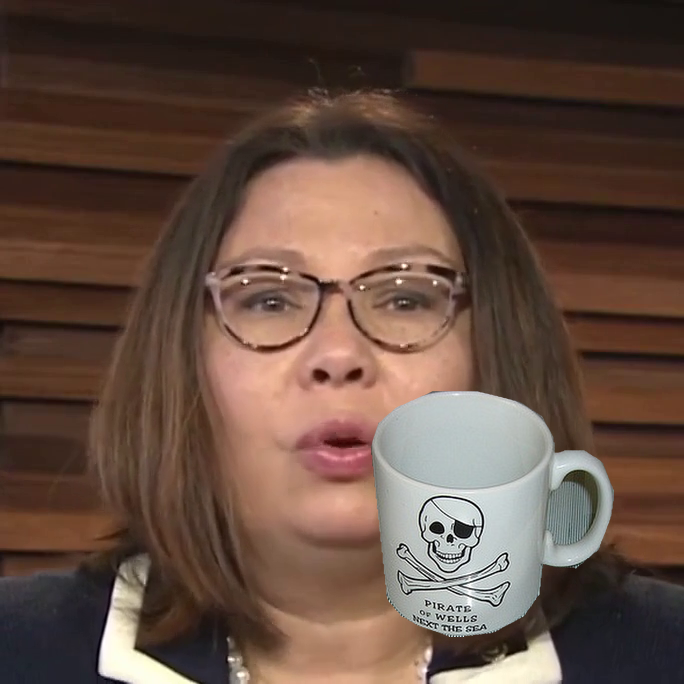}
        
        \small (b) 0--50\%
    \end{minipage}
    \hfill
    \begin{minipage}[t]{0.31\linewidth}
        \centering
        \includegraphics[width=\linewidth]{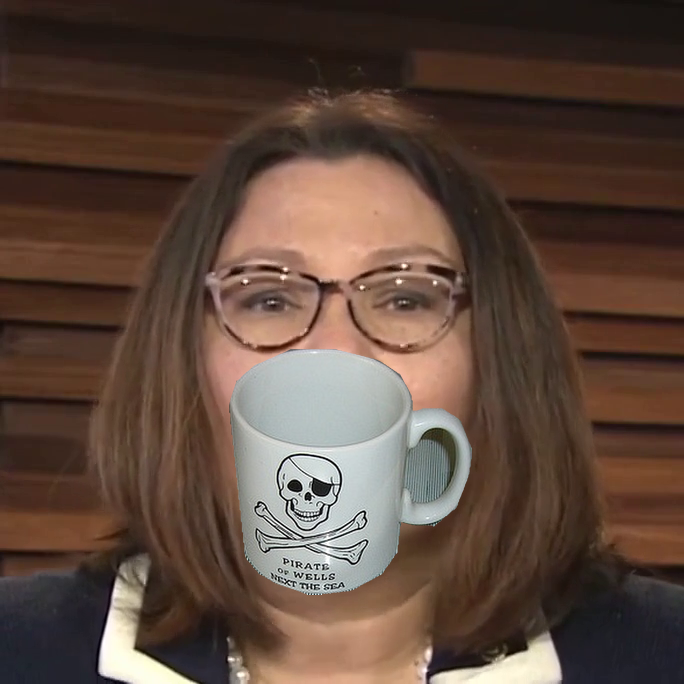}
        
        \small (c) 50--100\%
    \end{minipage}
    \caption{Examples of different mouth occlusion ratios.
    The three categories correspond to no mouth occlusion
    (0\%), partial mouth occlusion (0--50\%), and
    severe mouth occlusion (50--100\%), respectively.}
    \label{fig:occlusion_ratio_examples}
\end{figure}

To evaluate the robustness of our method to facial occlusions while avoiding ground truth lip shape leakage, we construct a facial occlusion test set based on the HDTF test set. We first use LivePortrait~\citep{guo2024liveportrait} to reconstruct the mouth motion of each video and paste only the reconstructed mouth region back onto the original frames. In this way, the facial appearance, head pose and background are largely preserved, while the original mouth shape is changed from the reference frames. As shown in Table~\ref{tab:reference_reconstruction}, the reconstructed frames achieve an SSIM of 0.991 and an $L_1$ distance of 0.005 outside the mouth region. The difference heatmaps in Figure~\ref{fig:difference_heatmap} further show that the reconstruction-induced changes are mainly concentrated around the mouth region, indicating that the non-mouth facial content is well preserved. Following the occlusion synthesis strategy ~\citep{voo2022delving}, we overlay hand occluders and randomly sampled objects on both the original and reconstructed frames using identical spatial placements and geometric transformations. Based on the ratio of the mouth region covered by the occluder, we divide the samples into three groups, 0\%, 0–50\% and 50–100\%. Representative examples of the three mouth occlusion levels are illustrated in Figure~\ref{fig:occlusion_ratio_examples}. The occluded original frames are used as ground truth targets, while the corresponding occluded reconstructed frames are used as model inputs. This paired construction enables a fair evaluation of occlusion robustness without directly exposing the ground truth mouth shape.
\begin{table}[t]
\centering
\caption{
Quantitative evaluation of the reconstructed reference frames.
}
\label{tab:reference_reconstruction}
\renewcommand{\arraystretch}{1.15}
\setlength{\tabcolsep}{10pt}
\begin{tabular}{lcc}
\toprule
Evaluation Region & SSIM $\uparrow$ & $L_1$ $\downarrow$ \\
\midrule
Full Face          & 0.979 & 0.009 \\
w/o Mouth Region   & \textbf{0.991} & \textbf{0.005} \\
\bottomrule
\end{tabular}
\end{table}
\begin{figure}[t]
    \centering
    \setlength{\tabcolsep}{1pt}
    \renewcommand{\arraystretch}{1.0}

    \newcommand{\visimg}[1]{%
        \raisebox{-0.4\height}{%
            \includegraphics[width=0.17\textwidth]{#1}%
        }
    }

    \newcommand{\heatmapimg}[1]{%
        \raisebox{-0.41\height}{%
            \includegraphics[height=0.181\textwidth]{#1}%
        }
    }

    \begin{tabular}{cccc}
        \small\textbf{Source}
        &
        \small\textbf{Generated}
        &
        \small\textbf{Heatmap}
        &
        \small\textbf{Overlay}
        \\

        \visimg{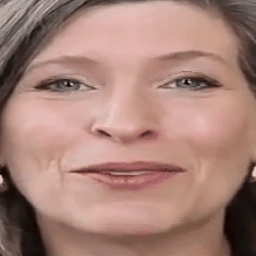}
        &
        \visimg{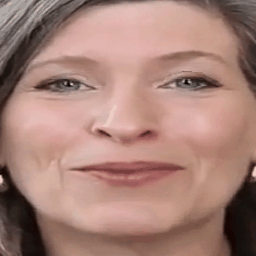}
        &
        \heatmapimg{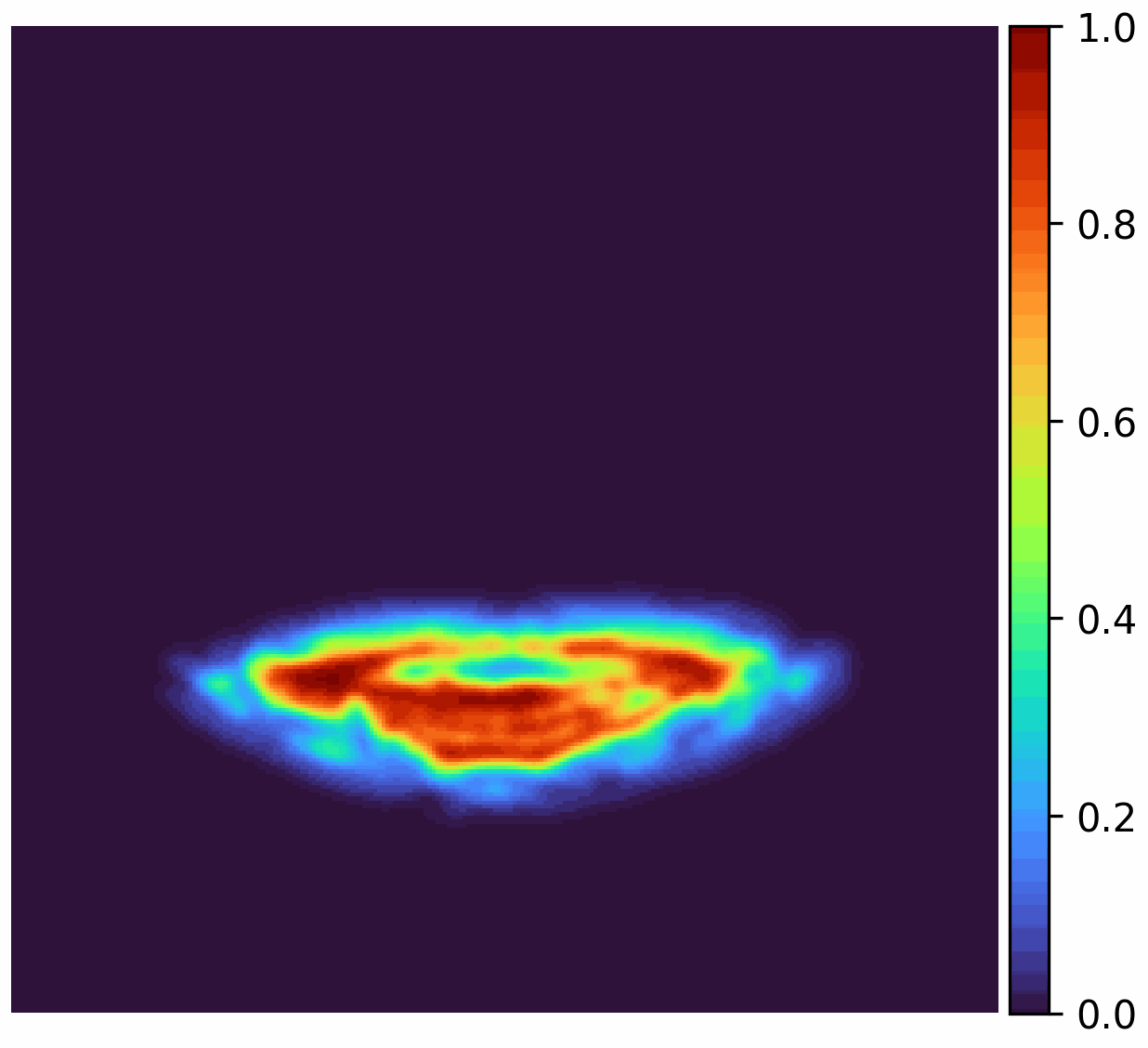}
        &
        \visimg{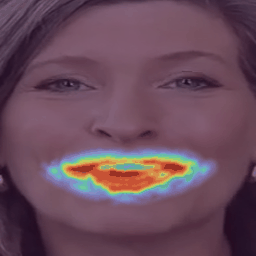}
        \\

        \visimg{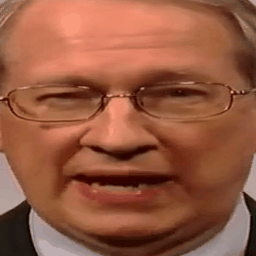}
        &
        \visimg{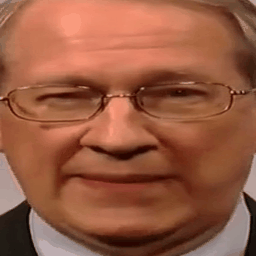}
        &
        \heatmapimg{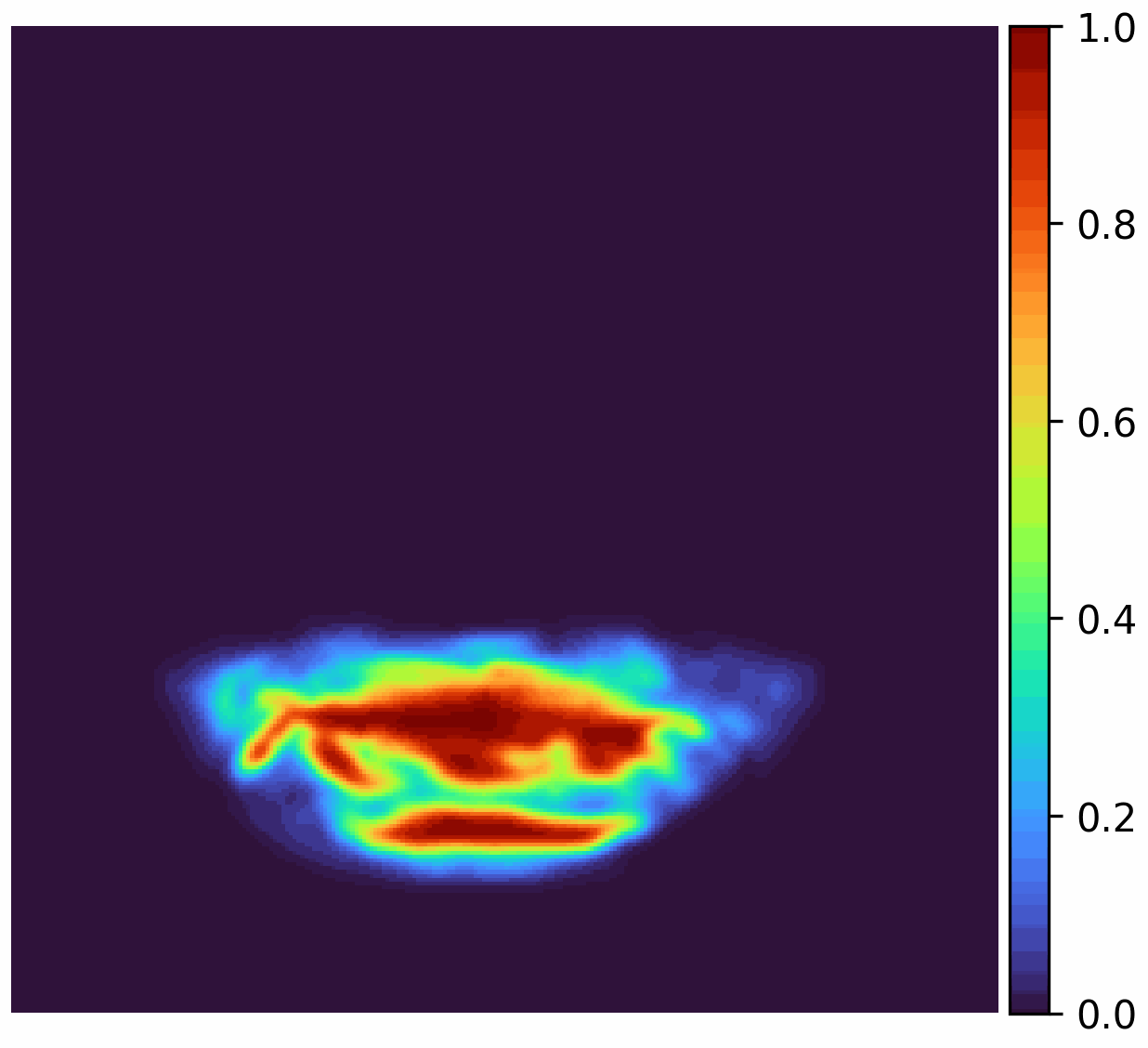}
        &
        \visimg{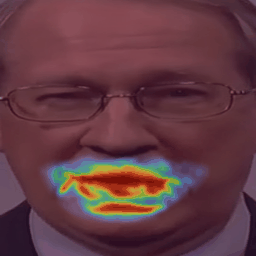}
        \\

        \visimg{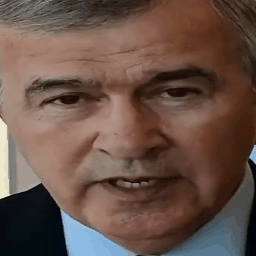}
        &
        \visimg{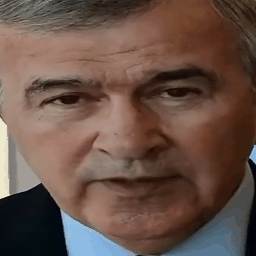}
        &
        \heatmapimg{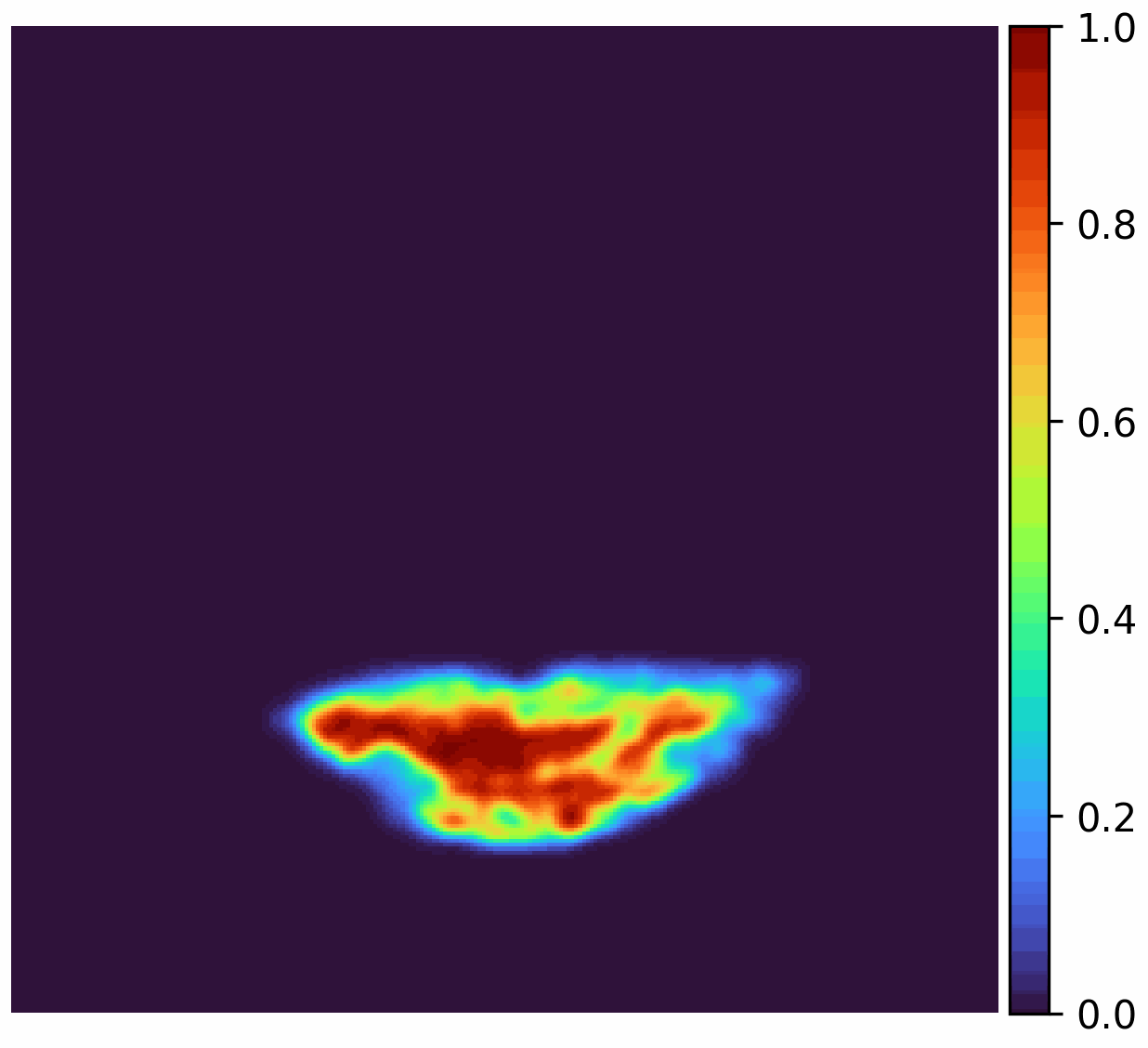}
        &
        \visimg{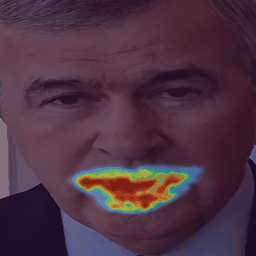}
        \\

        \visimg{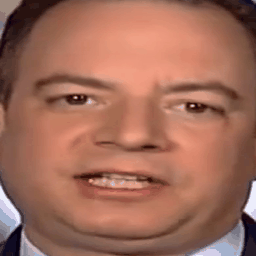}
        &
        \visimg{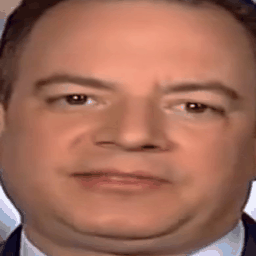}
        &
        \heatmapimg{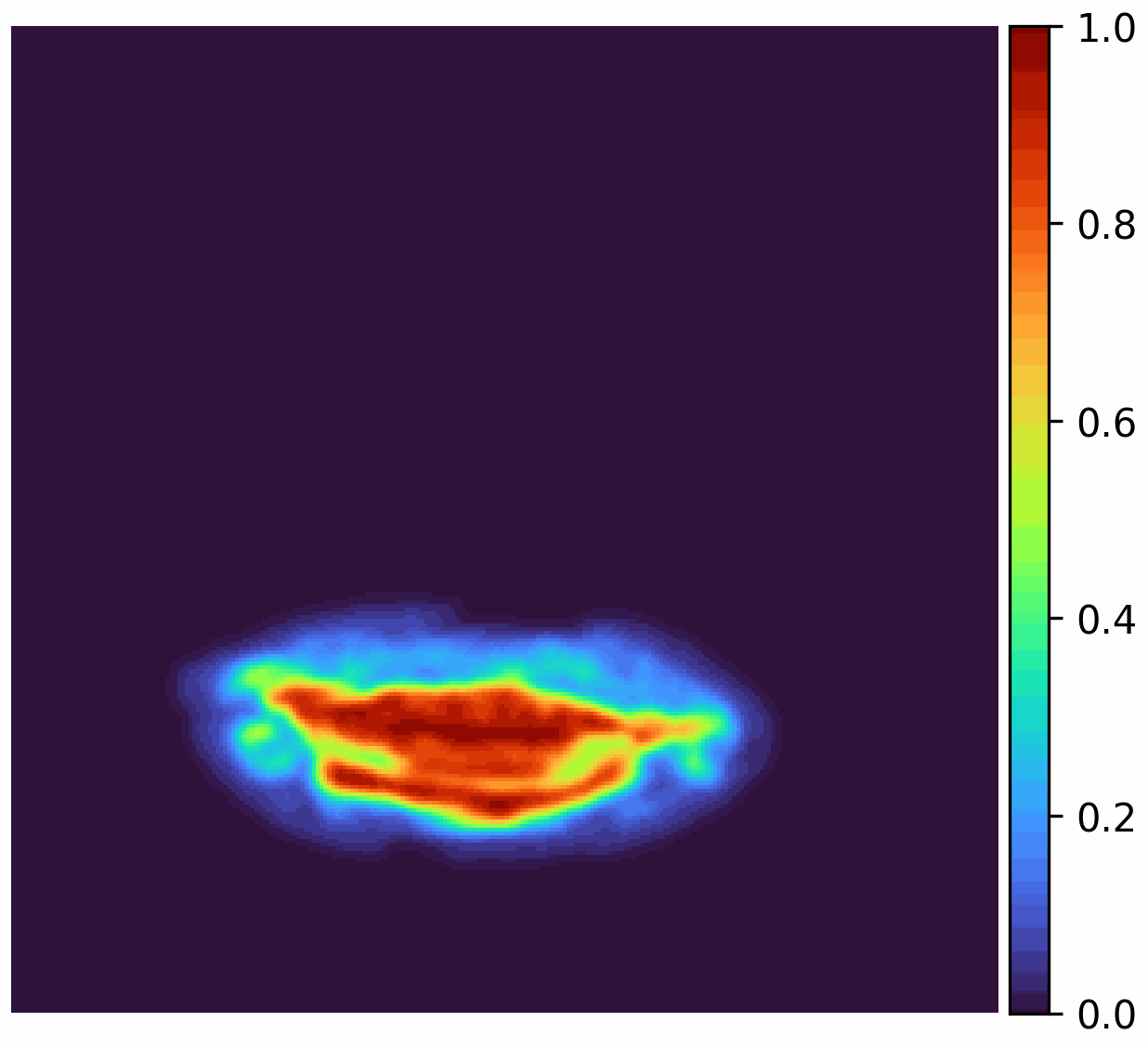}
        &
        \visimg{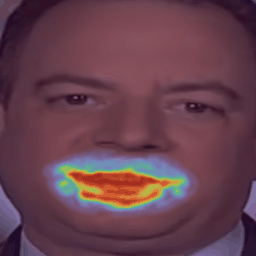}
        \\
    \end{tabular}

    \caption{
    Visualization of the differences between the source and generated frames.
    From left to right, each row shows the source frame, the corresponding
    generated frame, the pixel-wise difference heatmap and the heatmap
    overlaid on the generated frame. Warmer colors indicate larger differences.
    The differences are primarily concentrated around the mouth region,
    indicating that the model mainly modifies the lip area while preserving the rest of the facial appearance.
    }
    \label{fig:difference_heatmap}
\end{figure}

\section{Additional Experiments}
\subsection{Sensitivity to Occlusion Probability}
\begin{table}[t]
\centering
\caption{Effect of the occlusion probability $\rho_{\mathrm{occ}}$
under 50--100\% mouth occlusion.}
\label{tab:rho_occ}
\begin{tabular}{ccccc}
\toprule
$\rho_{\mathrm{occ}}$ & OCC-E$\downarrow$ & SSIM$\uparrow$
& LMD$\downarrow$ & PSNR$\uparrow$ \\
\midrule
0.02 & 5.54 & 0.95 & 2.15 & 30.77 \\
0.04 & 5.24 & 0.95 & 2.07 & 31.16 \\
0.06 & 4.83 & 0.95 & 2.12 & 31.01 \\
0.08 & 5.42 & 0.95 & 2.19 & 31.07 \\
0.10 & 5.21 & 0.95 & 2.23 & 31.10 \\
0.30 & 4.82 & 0.95 & 2.16 & 31.56 \\
0.60 & 4.61 & 0.95 & 2.26 & 31.89 \\
1.00 & 4.33 & 0.96 & 2.49 & 31.99 \\
\bottomrule
\end{tabular}
\end{table}
We analyze the sensitivity of OR-Talk to the occlusion probability $\rho_{\mathrm{occ}}$ under severe mouth occlusion, as shown in Table~\ref{tab:rho_occ}. Increasing $\rho_{\mathrm{occ}}$ generally improves occluder reconstruction, with lower OCC-E and higher PSNR. However, a larger occlusion probability gradually reduces the accuracy of mouth motion, as reflected by the increase in LMD. At $\rho_{\mathrm{occ}}=0.06$, the model achieves OCC-E 4.83, LMD 2.12, and PSNR 31.01. Further increasing $\rho_{\mathrm{occ}}$ improves OCC-E and PSNR, but leads to worse LMD. We therefore set $\rho_{\mathrm{occ}}=0.06$ in all experiments to balance
occluder reconstruction and mouth shape accuracy.

\subsection{Qualitative Comparison with State-of-the-Art Methods}
\label{sec:qualitative_comparison_generation}
\begin{figure*}[t]
\centering
\scriptsize
\setlength{\tabcolsep}{2pt}           
\renewcommand{\arraystretch}{1.1}     

\newcommand{\qualimg}[1]{%
    \includegraphics[width=0.087\textwidth]{#1}%
}

\newcommand{\audioimg}[1]{%
    \includegraphics[
        width=0.0512\textwidth,        
        trim=8 8 8 8,
        clip
    ]{#1}%
}

\newcommand{\rowlabel}[1]{%
    \raisebox{\dimexpr0.038\textwidth-0.5\height\relax}{#1}%
}

\begin{tabular}{c c c c c c c c c c}
    &
    \multicolumn{3}{c}{\textbf{HDTF}}
    &
    \multicolumn{3}{c}{\textbf{LRS2}}
    &
    \multicolumn{3}{c}{\textbf{VoxCeleb2}}
    \\
    \cmidrule(lr){2-4}
    \cmidrule(lr){5-7}
    \cmidrule(lr){8-10}

    \noalign{\vskip 1pt}
    \rowlabel{\textbf{Input audio}}
    & \qualimg{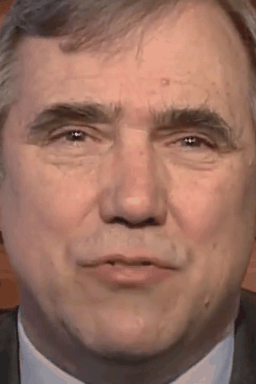}
    & \qualimg{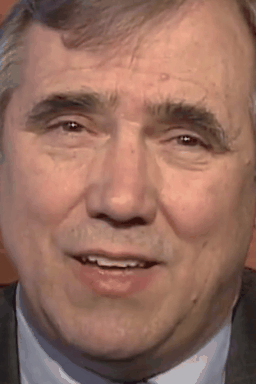}
    & \qualimg{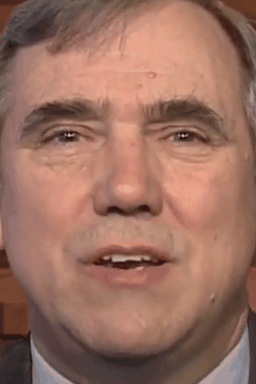}
    & \qualimg{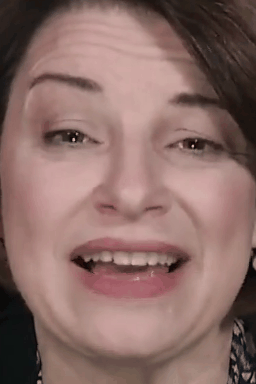}
    & \qualimg{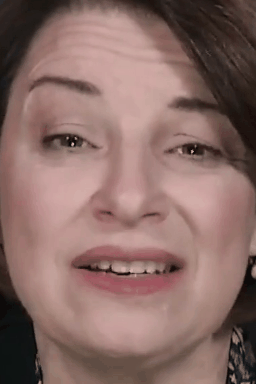}
    & \qualimg{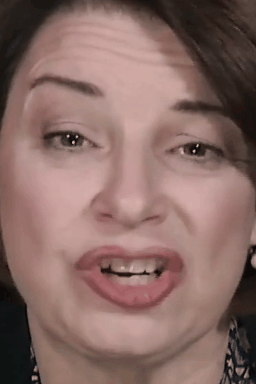}
    & \qualimg{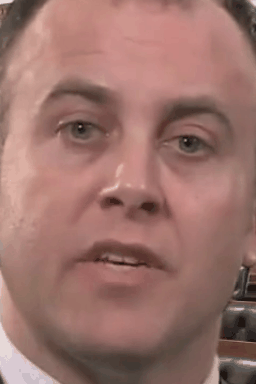}
    & \qualimg{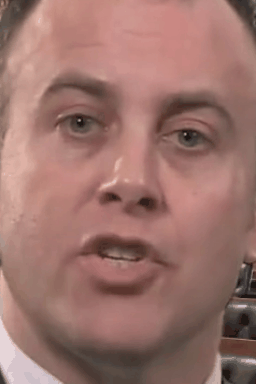}
    & \qualimg{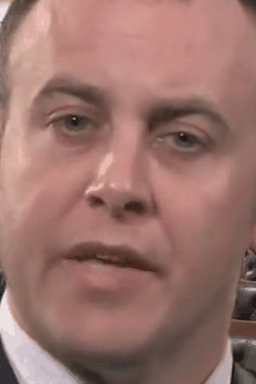}
    \\

    \rowlabel{\textbf{Input video}}
    & \qualimg{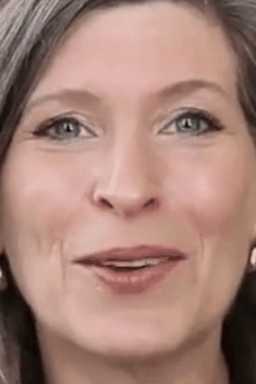}
    & \qualimg{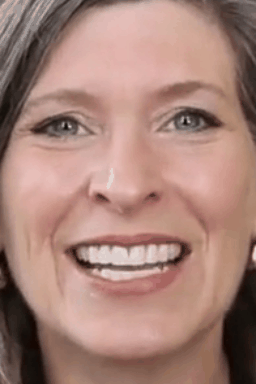}
    & \qualimg{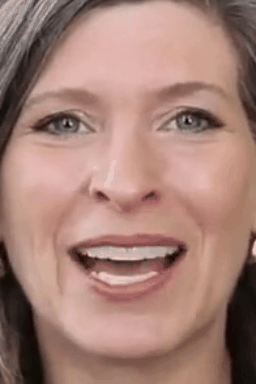}
    & \qualimg{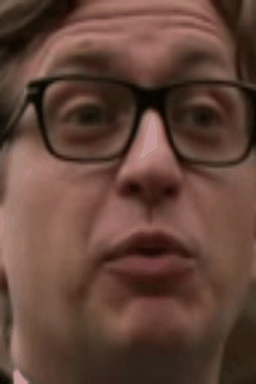}
    & \qualimg{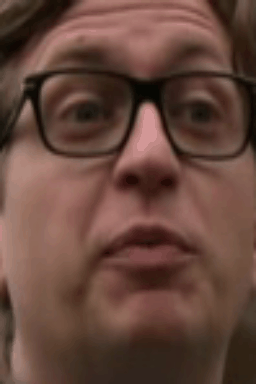}
    & \qualimg{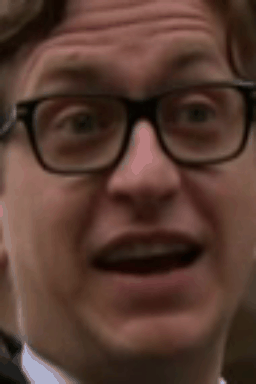}
    & \qualimg{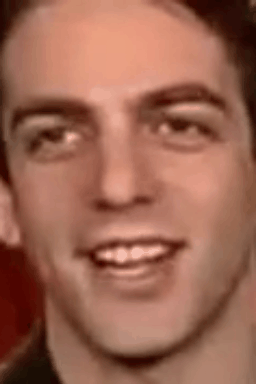}
    & \qualimg{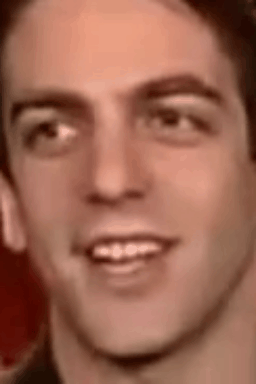}
    & \qualimg{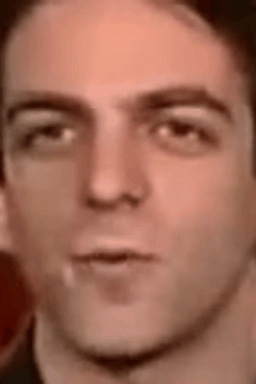}
    \\

    \noalign{\vskip 1pt}
    \hline
    \noalign{\vskip 1pt}

    \rowlabel{Wav2Lip}
    & \qualimg{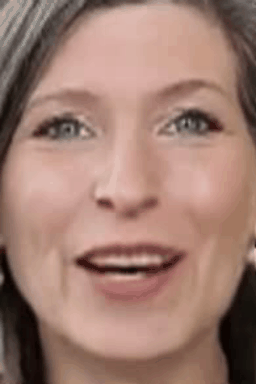}
    & \qualimg{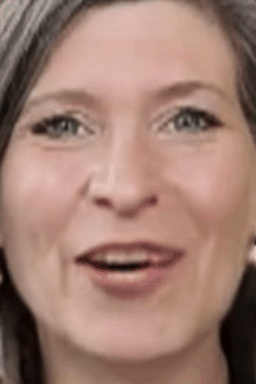}
    & \qualimg{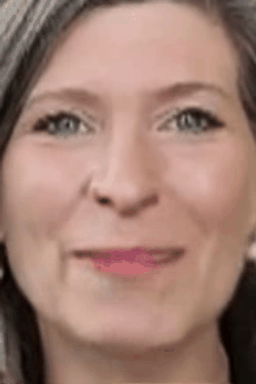}
    & \qualimg{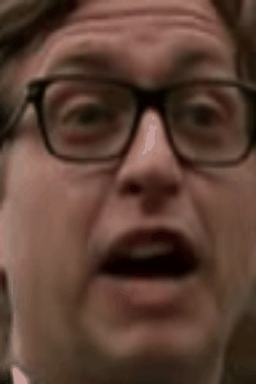}
    & \qualimg{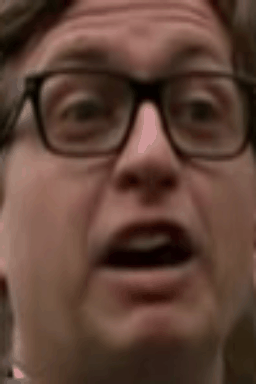}
    & \qualimg{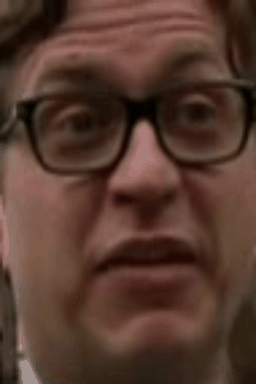}
    & \qualimg{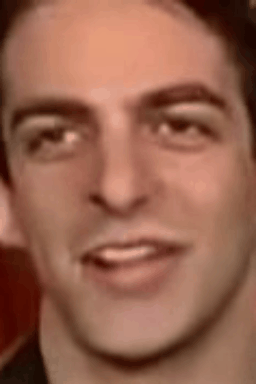}
    & \qualimg{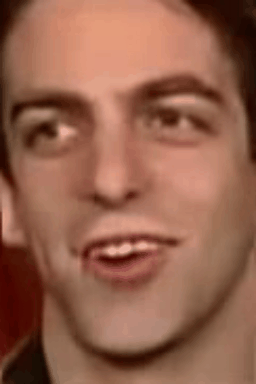}
    & \qualimg{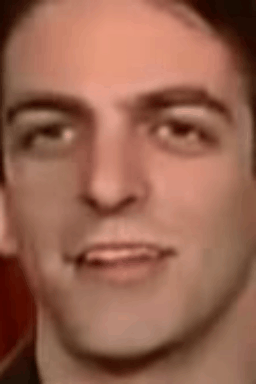}
    \\

    \rowlabel{DINet}
    & \qualimg{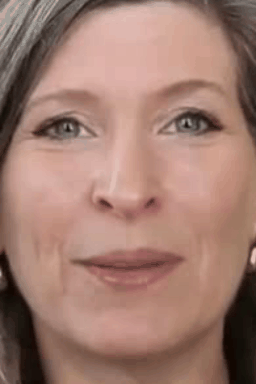}
    & \qualimg{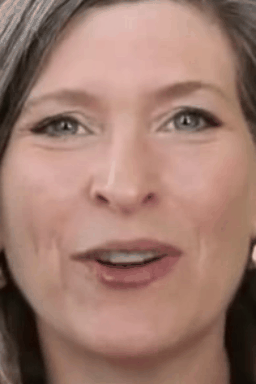}
    & \qualimg{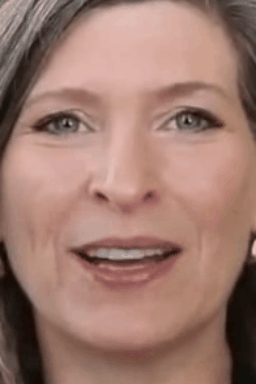}
    & \qualimg{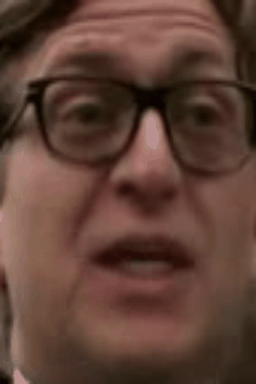}
    & \qualimg{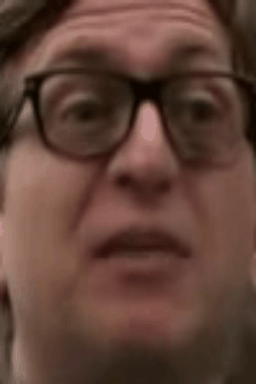}
    & \qualimg{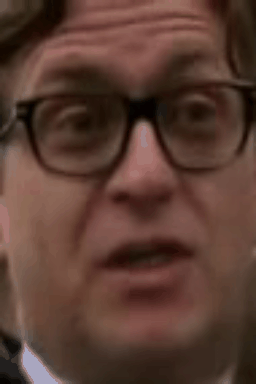}
    & \qualimg{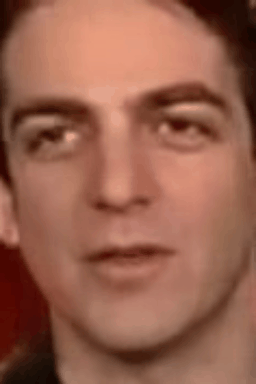}
    & \qualimg{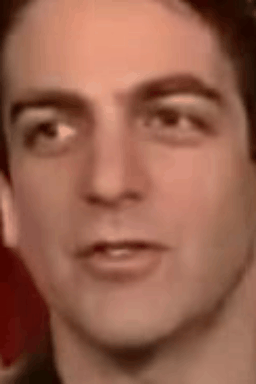}
    & \qualimg{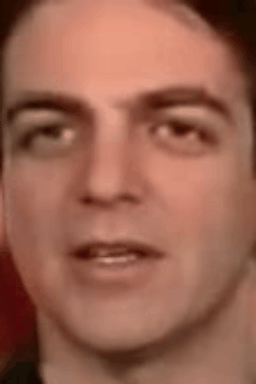}
    \\

    \rowlabel{IP-LAP}
    & \qualimg{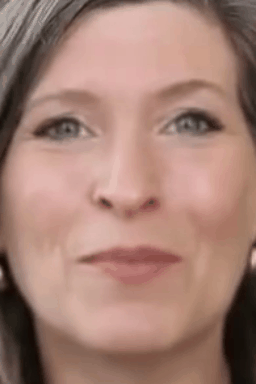}
    & \qualimg{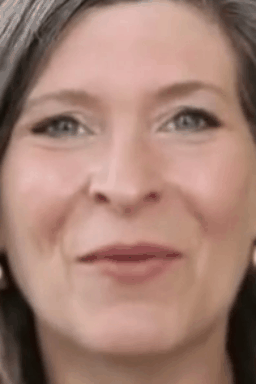}
    & \qualimg{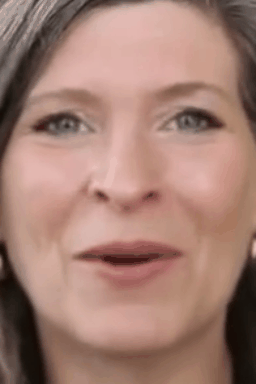}
    & \qualimg{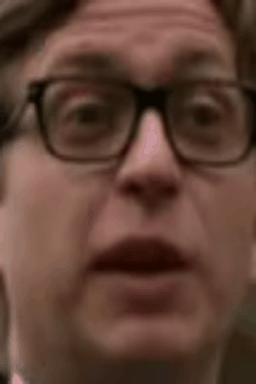}
    & \qualimg{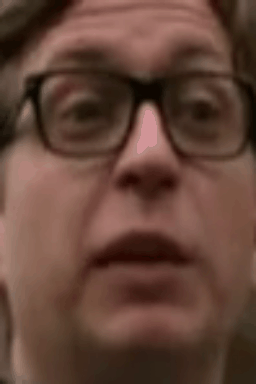}
    & \qualimg{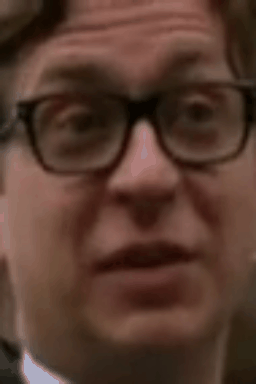}
    & \qualimg{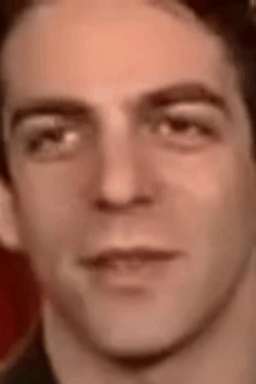}
    & \qualimg{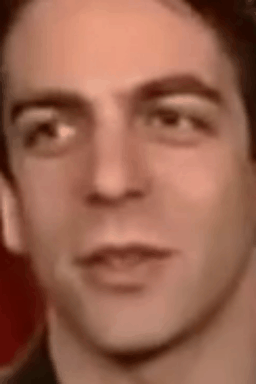}
    & \qualimg{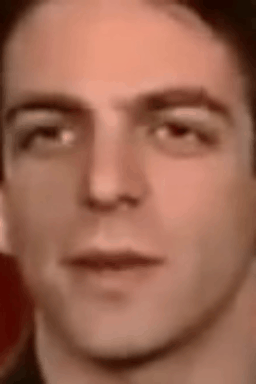}
    \\

    \rowlabel{MuseTalk}
    & \qualimg{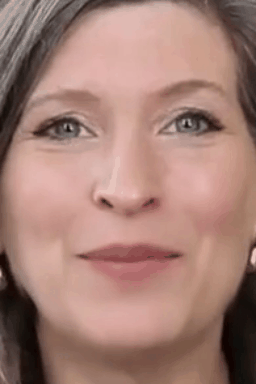}
    & \qualimg{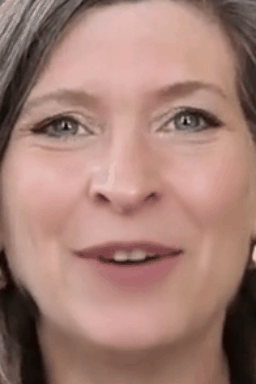}
    & \qualimg{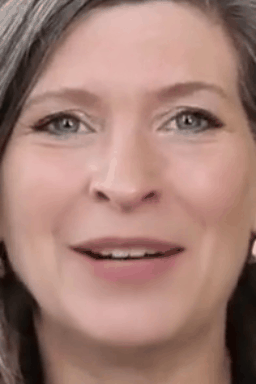}
    & \qualimg{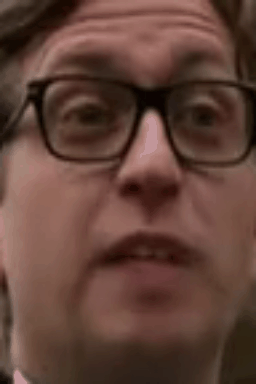}
    & \qualimg{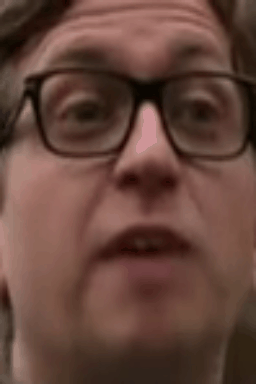}
    & \qualimg{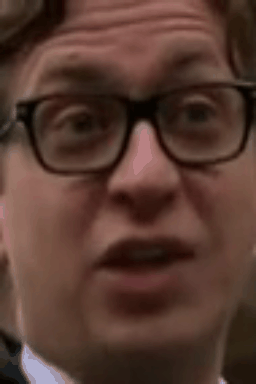}
    & \qualimg{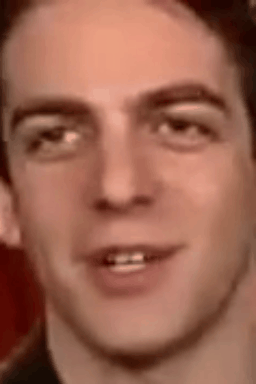}
    & \qualimg{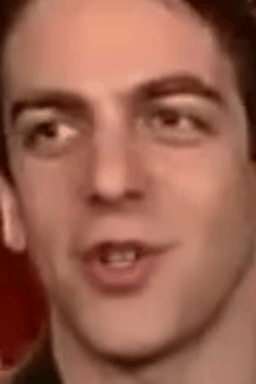}
    & \qualimg{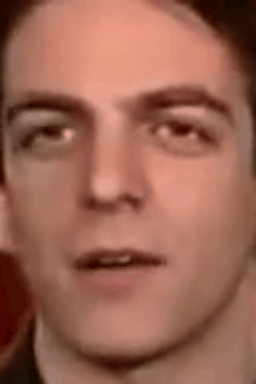}
    \\

    \rowlabel{VideoReTalking}
    & \qualimg{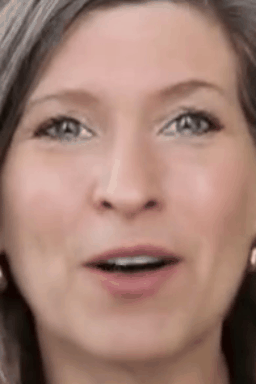}
    & \qualimg{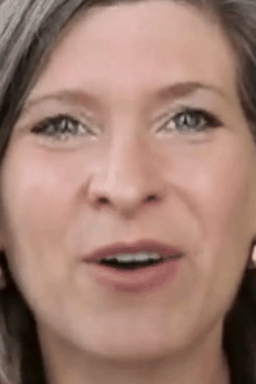}
    & \qualimg{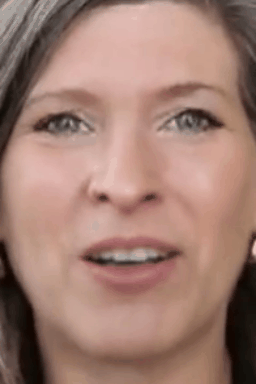}
    & \qualimg{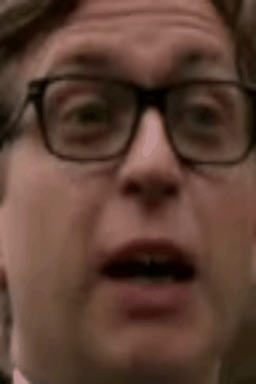}
    & \qualimg{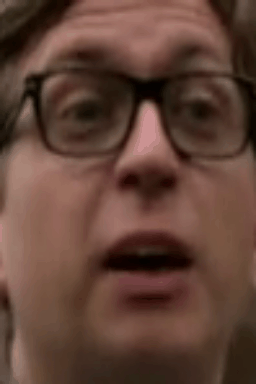}
    & \qualimg{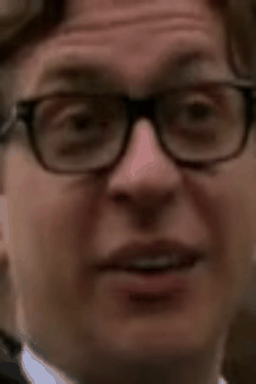}
    & \qualimg{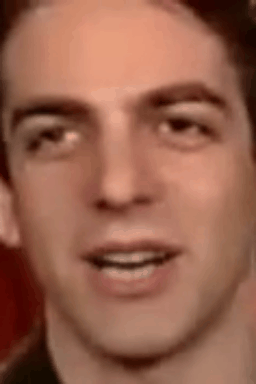}
    & \qualimg{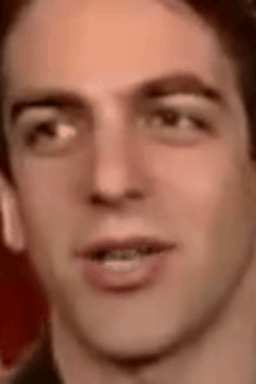}
    & \qualimg{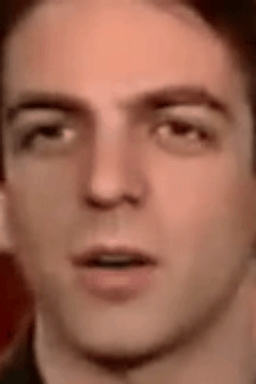}
    \\

    \rowlabel{LatentSync}
    & \qualimg{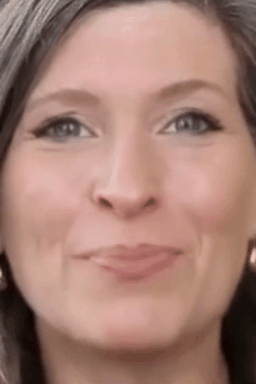}
    & \qualimg{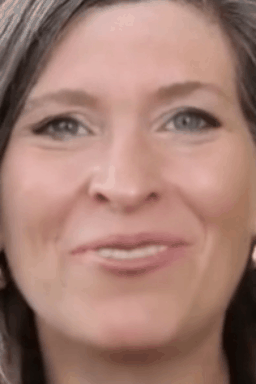}
    & \qualimg{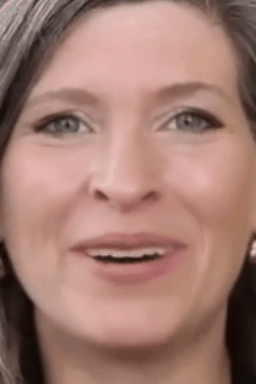}
    & \qualimg{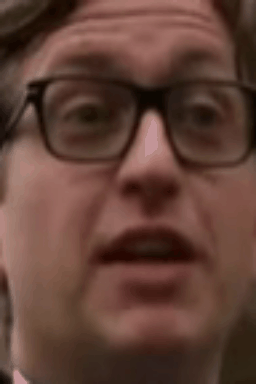}
    & \qualimg{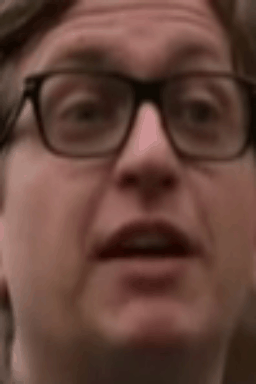}
    & \qualimg{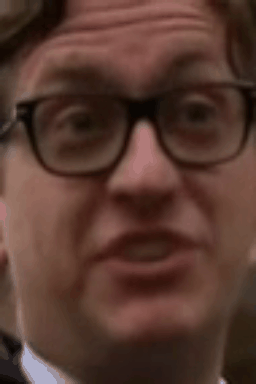}
    & \qualimg{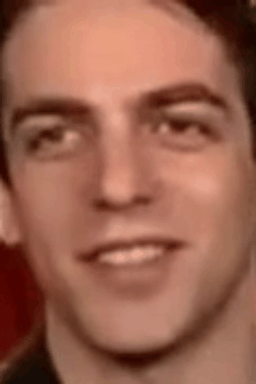}
    & \qualimg{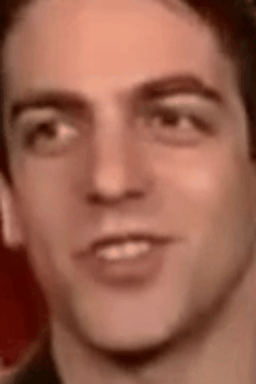}
    & \qualimg{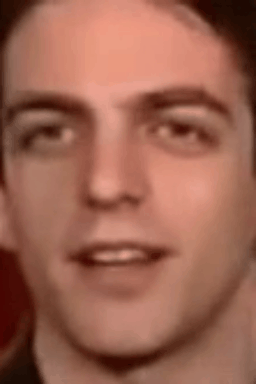}
    \\

    \rowlabel{X-Dub}
    & \qualimg{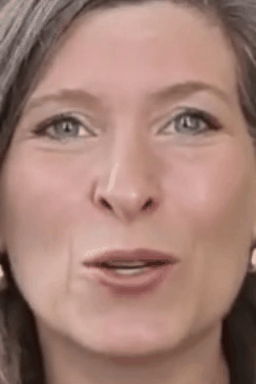}
    & \qualimg{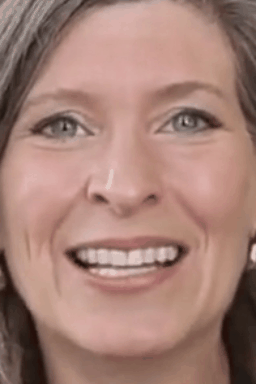}
    & \qualimg{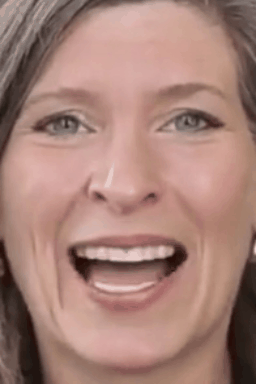}
    & \qualimg{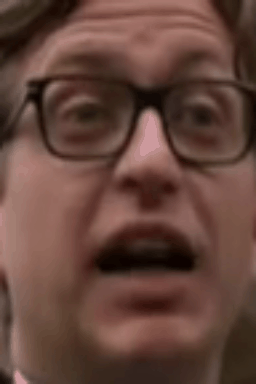}
    & \qualimg{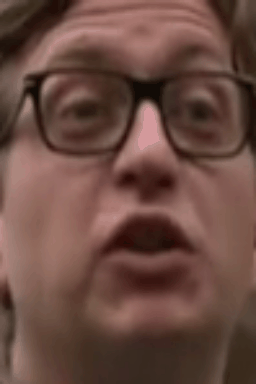}
    & \qualimg{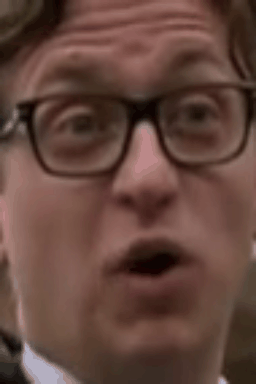}
    & \qualimg{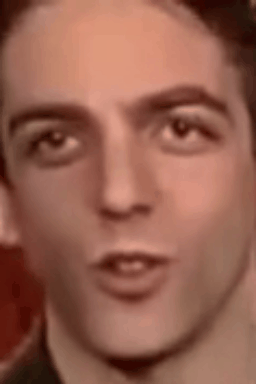}
    & \qualimg{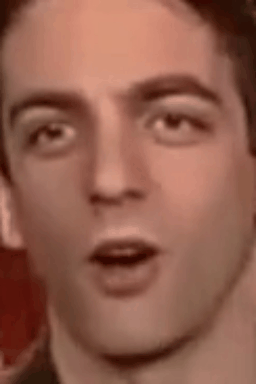}
    & \qualimg{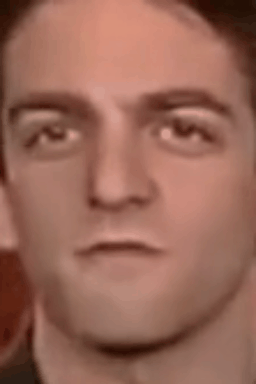}
    \\

    \rowlabel{KeySync}
    & \qualimg{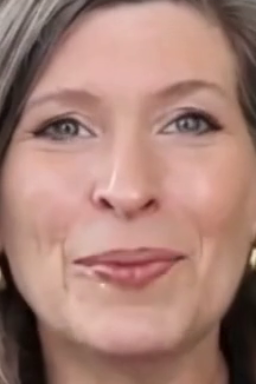}
    & \qualimg{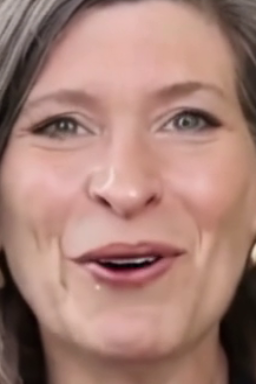}
    & \qualimg{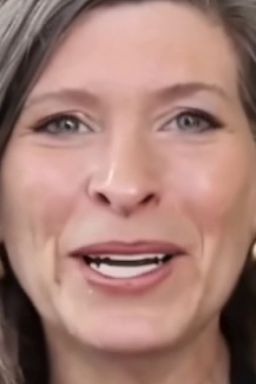}
    & \qualimg{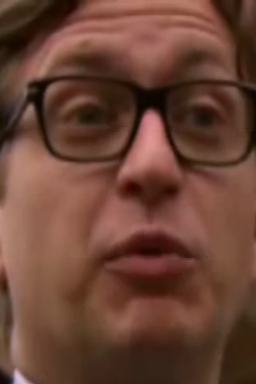}
    & \qualimg{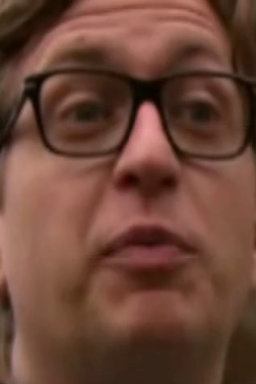}
    & \qualimg{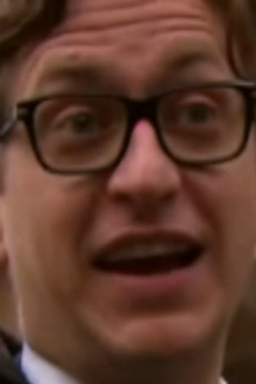}
    & \qualimg{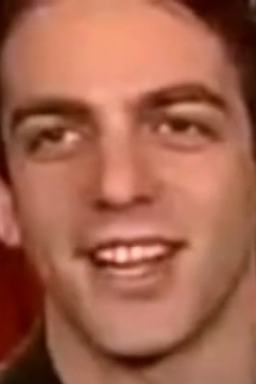}
    & \qualimg{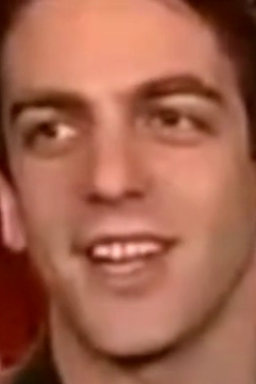}
    & \qualimg{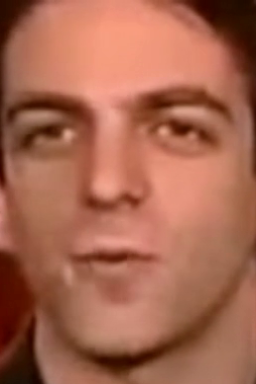}
    \\

    \noalign{\vskip 1pt}
    \hline
    \noalign{\vskip 1pt}

    \rowlabel{\textbf{OR-Talk}}
    & \qualimg{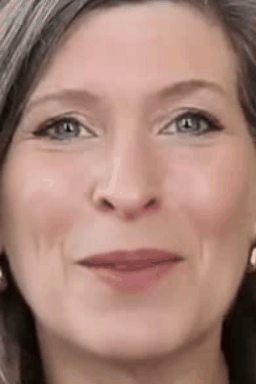}
    & \qualimg{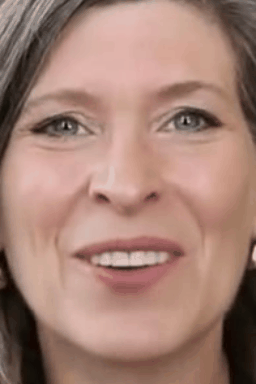}
    & \qualimg{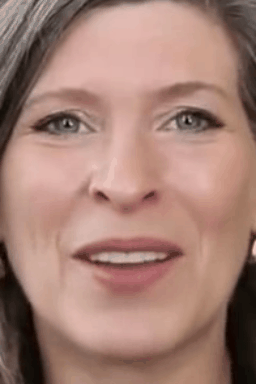}
    & \qualimg{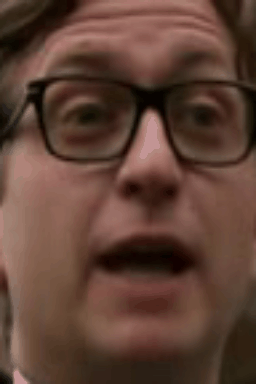}
    & \qualimg{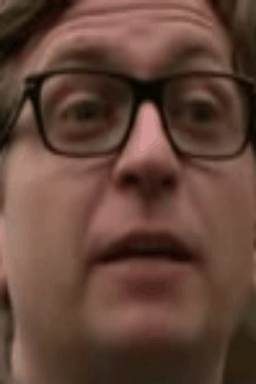}
    & \qualimg{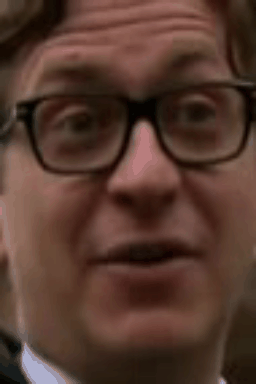}
    & \qualimg{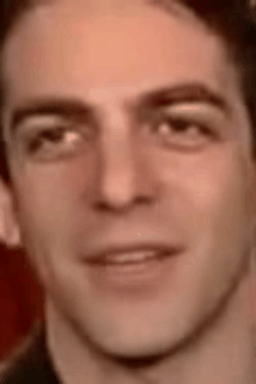}
    & \qualimg{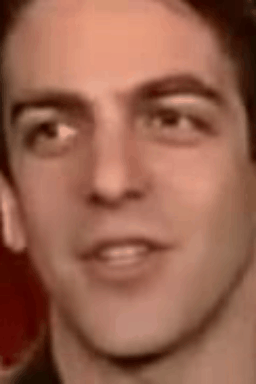}
    & \qualimg{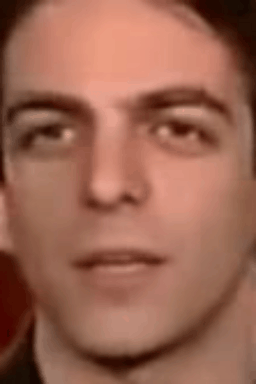}
    \\

\end{tabular}

\vspace{-1mm}
\caption{
Qualitative comparison with state-of-the-art lip synchronization methods on the HDTF, LRS2 and VoxCeleb2 datasets.
}

\label{fig:qualitative_comparison_three_datasets}

\end{figure*}

We provide additional qualitative comparisons with state-of-the-art lip synchronization methods on the HDTF, LRS2 and VoxCeleb2 datasets 
in Figure~\ref{fig:qualitative_comparison_three_datasets}. The first row presents the input audio together with the corresponding video frames, while the second row shows the input video frames. The remaining rows present the generated results of different methods. Compared with existing approaches, OR-Talk produces clearer and more complete mouth structures and generates lip shapes that are more consistent with the corresponding audio conditions. In addition, OR-Talk better preserves facial details outside the mouth region, reducing visual artifacts and maintaining coherent facial appearance across different datasets. These qualitative results further demonstrate the effectiveness and generalization ability of OR-Talk across diverse identities and speech conditions.

\subsection{Qualitative Evaluation on AIGC-LipSync}
\label{sec:Evaluation_on_argc}

We further evaluate OR-Talk on occluded samples from the AIGC-LipSync benchmark to examine its generalization under more realistic facial occlusions.

\begin{figure*}[t]
\centering

\begin{minipage}{0.08\textwidth}
\centering
\tiny\textbf{Wav2Lip}
\end{minipage}
\begin{minipage}{0.08\textwidth}
\centering
\tiny\textbf{DINet}
\end{minipage}
\begin{minipage}{0.08\textwidth}
\centering
\tiny\textbf{IP-LAP}
\end{minipage}
\begin{minipage}{0.08\textwidth}
\centering
\hspace*{-0.4mm}\mbox{\tiny\textbf{MuseTalk}}
\end{minipage}
\begin{minipage}{0.08\textwidth}
\centering
\hspace*{-2.1mm}\mbox{\tiny\textbf{VideoReTalking}}
\end{minipage}
\begin{minipage}{0.08\textwidth}
\centering
\hspace*{0.4mm}\mbox{\tiny\textbf{LatentSync}}
\end{minipage}
\begin{minipage}{0.08\textwidth}
\centering
\tiny\textbf{X-Dub}
\end{minipage}
\begin{minipage}{0.08\textwidth}
\centering
\tiny\textbf{KeySync}
\end{minipage}
\begin{minipage}{0.08\textwidth}
\centering
\tiny\textbf{OR-Talk}
\end{minipage}
\begin{minipage}{0.08\textwidth}
\centering
\tiny\textbf{Input Video}
\end{minipage}
\begin{minipage}{0.08\textwidth}
\centering
\tiny\textbf{Input Audio}
\end{minipage}

\vspace{2pt}

\includegraphics[width=0.08\textwidth]{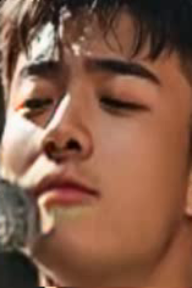}
\includegraphics[width=0.08\textwidth]{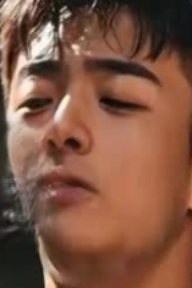}
\includegraphics[width=0.08\textwidth]{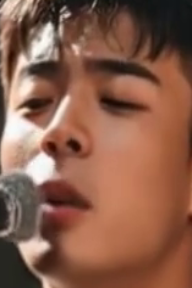}
\includegraphics[width=0.08\textwidth]{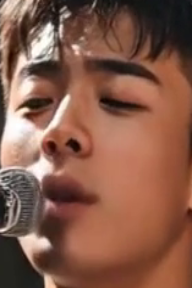}
\includegraphics[width=0.08\textwidth]{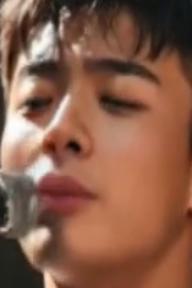}
\includegraphics[width=0.08\textwidth]{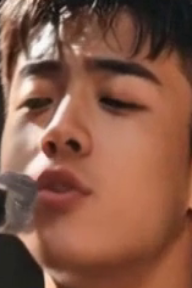}
\includegraphics[width=0.08\textwidth]{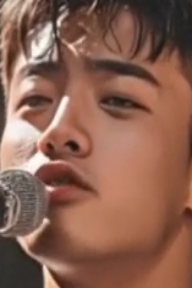}
\includegraphics[width=0.08\textwidth]{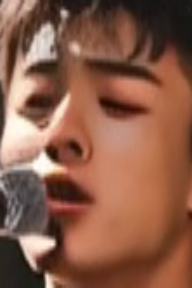}
\includegraphics[width=0.08\textwidth]{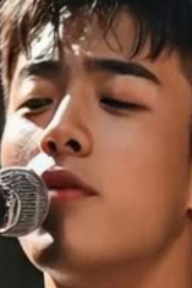}
\includegraphics[width=0.08\textwidth]{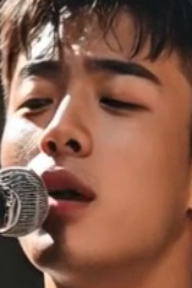}
\includegraphics[width=0.08\textwidth]{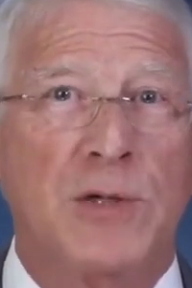}
\vspace{2pt}

\includegraphics[width=0.08\textwidth]{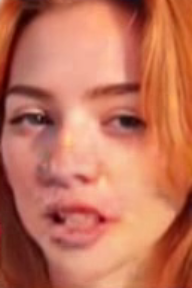}
\includegraphics[width=0.08\textwidth]{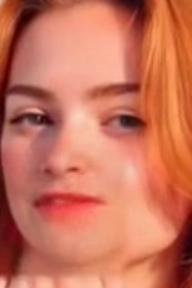}
\includegraphics[width=0.08\textwidth]{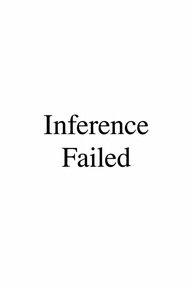}
\includegraphics[width=0.08\textwidth]{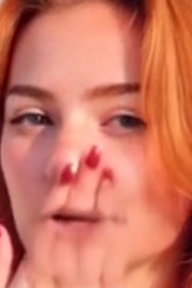}
\includegraphics[width=0.08\textwidth]{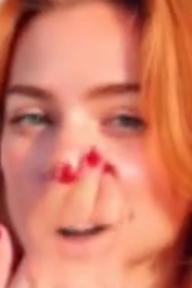}
\includegraphics[width=0.08\textwidth]{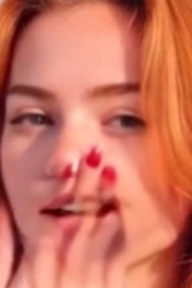}
\includegraphics[width=0.08\textwidth]{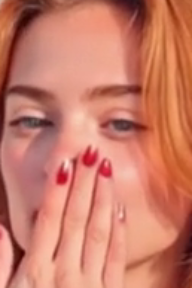}
\includegraphics[width=0.08\textwidth]{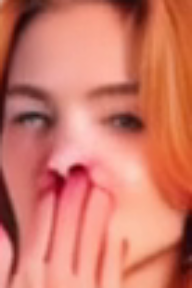}
\includegraphics[width=0.08\textwidth]{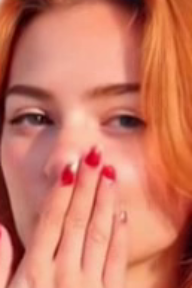}
\includegraphics[width=0.08\textwidth]{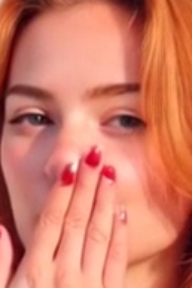}
\includegraphics[width=0.08\textwidth]{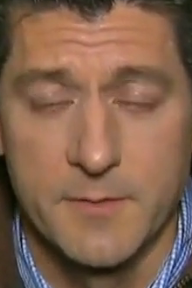}
\vspace{2pt}

\includegraphics[width=0.08\textwidth]{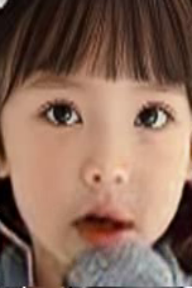}
\includegraphics[width=0.08\textwidth]{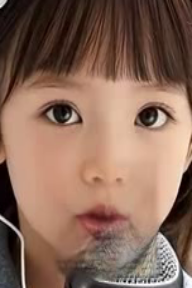}
\includegraphics[width=0.08\textwidth]{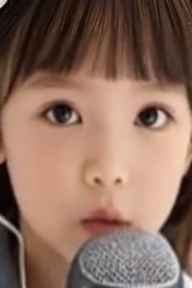}
\includegraphics[width=0.08\textwidth]{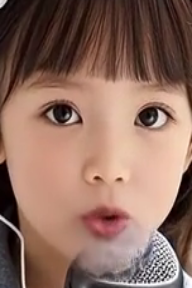}
\includegraphics[width=0.08\textwidth]{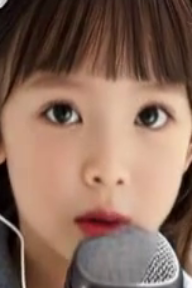}
\includegraphics[width=0.08\textwidth]{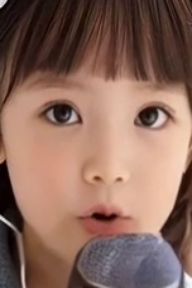}
\includegraphics[width=0.08\textwidth]{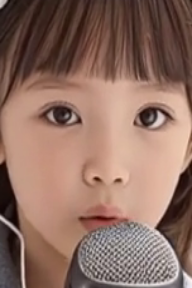}
\includegraphics[width=0.08\textwidth]{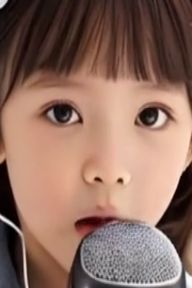}
\includegraphics[width=0.08\textwidth]{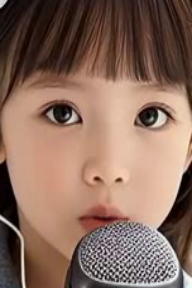}
\includegraphics[width=0.08\textwidth]{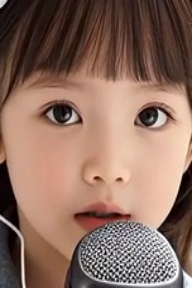}
\includegraphics[width=0.08\textwidth]{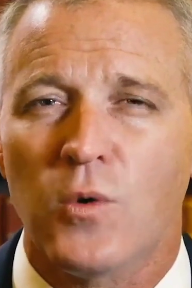}
\vspace{2pt}

\includegraphics[width=0.08\textwidth]{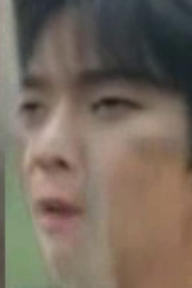}
\includegraphics[width=0.08\textwidth]{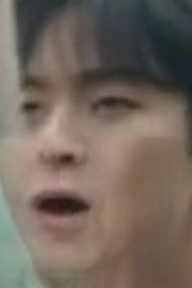}
\includegraphics[width=0.08\textwidth]{images/exp4_wild/failed.png}
\includegraphics[width=0.08\textwidth]{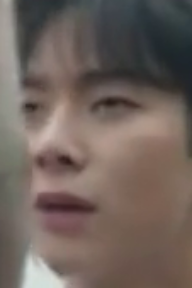}
\includegraphics[width=0.08\textwidth]{images/exp4_wild/failed.png}
\includegraphics[width=0.08\textwidth]{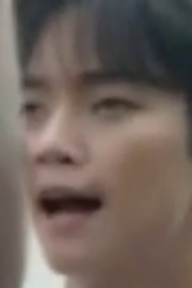}
\includegraphics[width=0.08\textwidth]{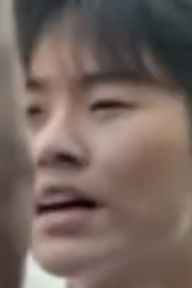}
\includegraphics[width=0.08\textwidth]{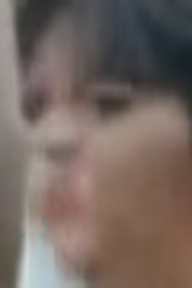}
\includegraphics[width=0.08\textwidth]{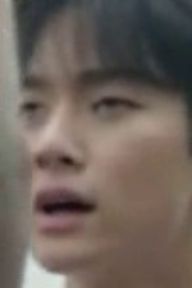}
\includegraphics[width=0.08\textwidth]{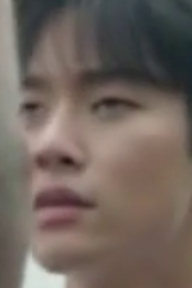}
\includegraphics[width=0.08\textwidth]{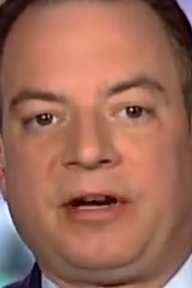}
\vspace{2pt}

\includegraphics[width=0.08\textwidth]{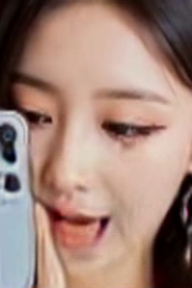}
\includegraphics[width=0.08\textwidth]{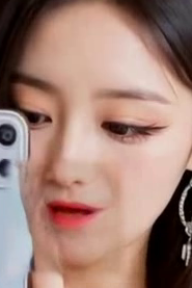}
\includegraphics[width=0.08\textwidth]{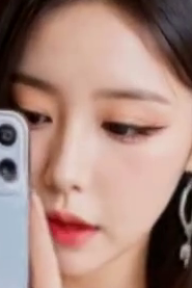}
\includegraphics[width=0.08\textwidth]{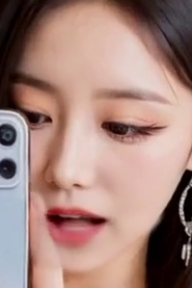}
\includegraphics[width=0.08\textwidth]{images/exp4_wild/failed.png}
\includegraphics[width=0.08\textwidth]{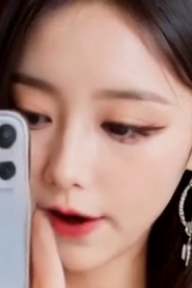}
\includegraphics[width=0.08\textwidth]{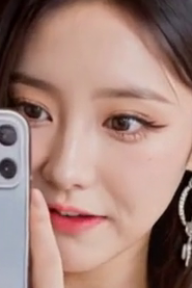}
\includegraphics[width=0.08\textwidth]{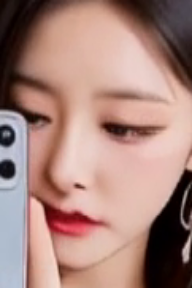}
\includegraphics[width=0.08\textwidth]{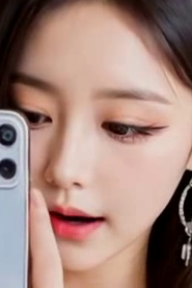}
\includegraphics[width=0.08\textwidth]{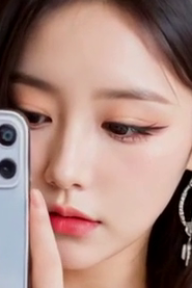}
\includegraphics[width=0.08\textwidth]{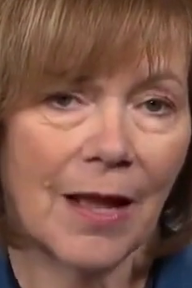}
\caption{
Qualitative Comparison on Occluded Samples from AIGC-LipSync
}
\label{fig:qual_occ_wild}

\end{figure*}

As shown in Figure~\ref{fig:qual_occ_wild}, several competing methods tend to distort or overwrite the occluder when synthesizing the mouth region and visible artifacts may also appear around occlusion boundaries. Both X-Dub and OR-Talk are able to preserve and reconstruct the occluder relatively well. However, X-Dub often exhibits insufficient color recovery in the generated results, resulting in noticeable appearance inconsistency. In contrast, OR-Talk better preserves the color and appearance of the occluders while maintaining plausible audio-driven mouth motion. These results demonstrate that OR-Talk achieves more consistent occlusion recovery under challenging real world conditions. Here, ``Inference Failed'' indicates that some baseline methods are unable to complete inference on certain test videos due to preprocessing failures or errors during the inference process.

\subsection{User Study}
\label{sec:user_study}
We conduct a pairwise human preference study to evaluate the audiovisual quality of the generated videos. We select 25 test videos from CelebV-Text~\citep{yu2023celebv}, covering cases both with and without facial occlusions, and compare OR-Talk with X-Dub, KeySync, and LatentSync.

Twenty-five participants take part in the study. For each of the six method pairs, each participant evaluates five distinct test videos, yielding 30 comparisons per participant and 750 judgments in total (125 per method pair). Video assignments are randomized, with the frequency of each test video's appearance balanced across the study. In each trial, participants view two outputs generated from the same test sample using the same audio input, with audio playback provided for both. Method identities are hidden, and the left--right order is randomized. Participants select the video they prefer based on its overall audiovisual quality, considering both visual quality and audio--visual synchronization.

\begin{figure}[t]
    \centering
    \includegraphics[width=0.85\linewidth]
    {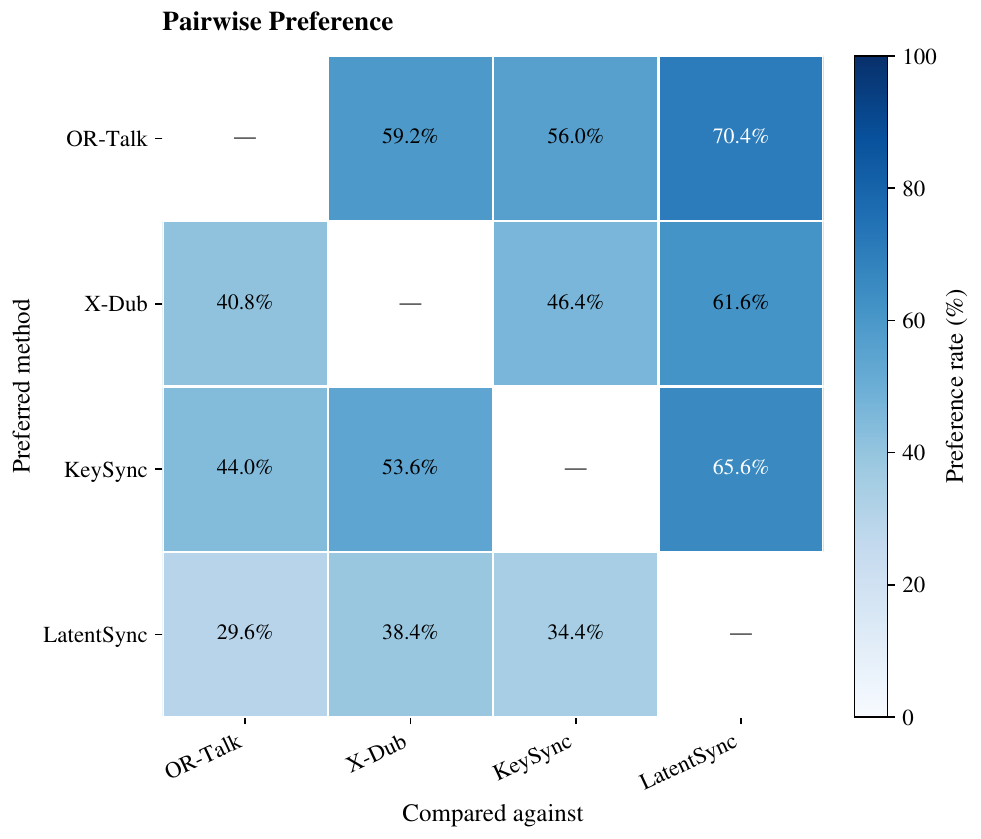}
    \caption{
       Pairwise human preferences for overall audiovisual quality.
    }
    \label{fig:human_pairwise}
\end{figure}

Figure~\ref{fig:human_pairwise} shows the pairwise preference results. OR-Talk is preferred over LatentSync in 70.4\% of judgments (88/125), X-Dub in 59.2\% (74/125), and KeySync in 56.0\% (70/125). It thus receives a majority of votes in all three comparisons, with the largest margin over LatentSync.

\begin{figure}[t]
    \centering
    \includegraphics[width=0.88\linewidth]
    {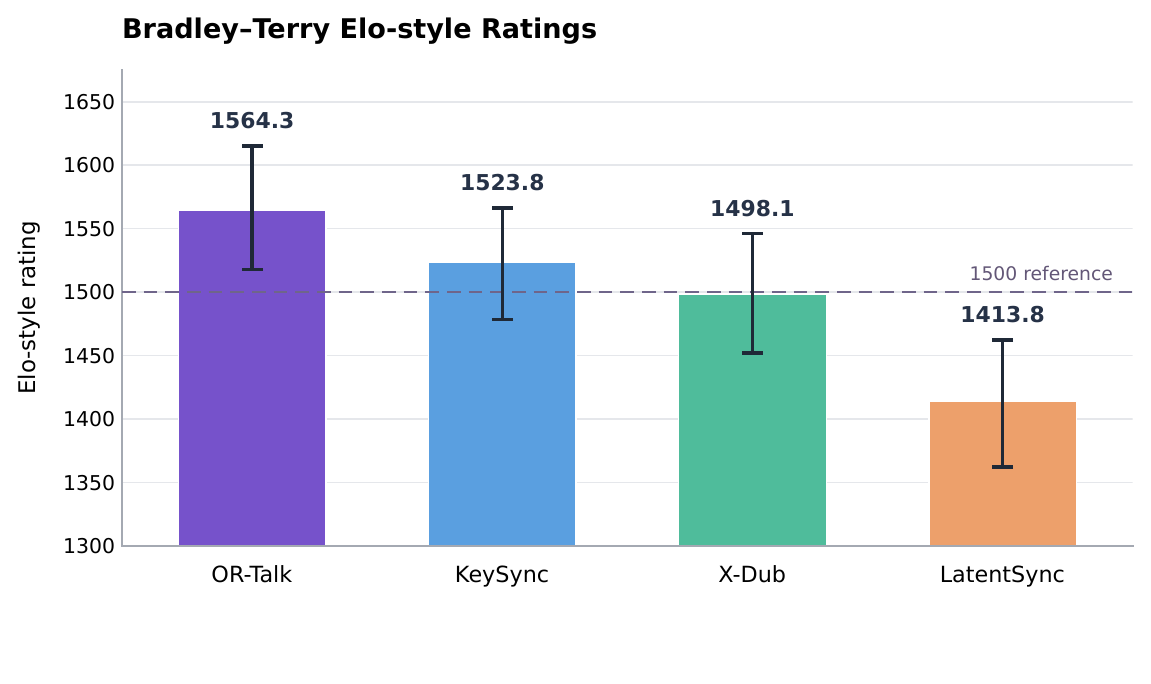}
    \caption{
        Bradley--Terry preference estimates on an Elo-style
        scale, with 95\% bootstrap confidence intervals.
    }
    \label{fig:human_elo}
\end{figure}

To summarize preferences across all four methods, we fit a Bradley--Terry model to the pairwise judgments and convert the estimated scores to an Elo-style rating scale centered at 1500~\citep{Elo1978TheRO}. OR-Talk has the highest estimated rating at 1564.3, followed by KeySync (1523.8), X-Dub (1498.1), and LatentSync (1413.8), as shown in Figure~\ref{fig:human_elo}. We report 95\% bootstrap confidence intervals from 5,000 replicates, resampling participants and videos to account for variation across both.

\section{Detailed Network Architectures}
\label{app:architecture}

We provide the detailed architectures of the encoders
and decoder used in OR-Talk to facilitate reproducibility.
The network consists of three encoders for audio,
head pose, and identity representations, respectively,
followed by a hierarchical decoder for face reconstruction.

\subsection{Encoder Architectures}
\label{app:encoder}

\paragraph{Audio Encoder.}
The audio encoder takes a mel-spectrogram of size
$1 \times 80 \times 16$ as input and uses convolutional
blocks with channel dimensions of 32, 64, 128, 256,
and 512. The 64 and 128 channel stages downsample
the frequency dimension, producing a feature map of
size $512 \times 18 \times 16$. Bilinear interpolation
then resizes it to $512 \times 16 \times 16$ for
audio-visual fusion. All blocks use Group Normalization
with 8 groups and SiLU activations.

\paragraph{Head Pose Encoder.}
The head pose encoder takes a masked face image of
size $3 \times 256 \times 256$ as input. It contains
seven convolutional stages, reducing the spatial
resolution to $16 \times 16$ while increasing the
channel dimension to 512. The final feature map
encodes head pose and surrounding facial context.

\paragraph{Identity Encoder.}
The identity encoder shares the architecture of the
head pose encoder but takes a reference face image
as input. Its final $512 \times 16 \times 16$ feature
provides the global identity representation, while
intermediate features are used for multi-scale
appearance fusion during decoding.

Table~\ref{tab:encoder_arch} details the two visual
encoders. Both use residual convolutional blocks with
Group Normalization and SiLU activations.
The head pose encoder outputs F6, while the identity
encoder additionally provides F2--F5 as skip features.

\begin{table}[t]
\centering
\caption{
Architecture of the head pose and identity encoders.
Convolution specifications indicate input and output
channels, kernel size, and stride.
The residual convolution column lists the number and
kernel size of the residual convolutions at each stage.
Output sizes follow $C \times H \times W$.
}
\label{tab:encoder_arch}
\small
\setlength{\tabcolsep}{5pt}
\renewcommand{\arraystretch}{1.12}
\begin{tabular}{@{}lccc@{}}
\toprule
\textbf{Stage} &
\textbf{Convolution} &
\textbf{Residual Convs} &
\textbf{Output Size} \\
\midrule
F0 & $3 \to 16,\ 7\!\times\!7,\ s{=}1$
   & $1 \times (3\!\times\!3)$
   & $16 \times 256 \times 256$ \\
F1 & $16 \to 32,\ 3\!\times\!3,\ s{=}1$
   & $2 \times (3\!\times\!3)$
   & $32 \times 256 \times 256$ \\
F2 & $32 \to 64,\ 3\!\times\!3,\ s{=}2$
   & $3 \times (3\!\times\!3)$
   & $64 \times 128 \times 128$ \\
F3 & $64 \to 128,\ 3\!\times\!3,\ s{=}2$
   & $2 \times (3\!\times\!3)$
   & $128 \times 64 \times 64$ \\
F4 & $128 \to 256,\ 3\!\times\!3,\ s{=}2$
   & $2 \times (3\!\times\!3)$
   & $256 \times 32 \times 32$ \\
F5 & $256 \to 512,\ 3\!\times\!3,\ s{=}2$
   & $2 \times (3\!\times\!3)$
   & $512 \times 16 \times 16$ \\
F6 & $512 \to 512,\ 3\!\times\!3,\ s{=}1$
   & $3 \times (3\!\times\!3)$
   & $512 \times 16 \times 16$ \\
\bottomrule
\end{tabular}
\end{table}

Here, $s$ denotes the convolution stride, and output
sizes follow $C \times H \times W$. All residual
convolutions use $3 \times 3$ kernels with identity
shortcuts.

\subsection{Feature Fusion}
\label{app:feature_fusion}
The final head pose and identity features are first
combined by a merge block. The resulting visual
representation is then fused with the audio feature
through AACI, as described in Section~\ref{sec:aaci}.
This produces the fused feature
$F_{\mathrm{fused}} \in \mathbb{R}^{512 \times 16 \times 16}$,
which serves as the input to the hierarchical decoder.

\subsection{Decoder Architecture}
\label{app:decoder}

The decoder consists of an initial stage D0, four
upsampling stages D1--D4, and an output block.
D0 applies three 512-channel convolutions to
$F_{\mathrm{fused}}$ without changing its spatial resolution. Table~\ref{tab:decoder_arch} summarizes the decoder
architecture.

\paragraph{Upsampling and Skip Connections.}
At each upsampling stage, the decoder feature is
concatenated with the corresponding identity skip feature
at the same spatial resolution. The concatenated feature
is then upsampled using a transposed convolution.
Stages D1--D4 use identity features F5, F4, F3, and F2,
respectively. The resulting input channel dimensions
are 1024, 768, 384, and 192.

Each upsampling stage uses a $3 \times 3$ transposed
convolution with stride 2, padding 1, and output padding 1,
doubling the spatial resolution. Across the four stages,
the spatial resolution increases from $16 \times 16$ to
$256 \times 256$, while the output channel dimension
decreases from 512 to 64.

\paragraph{Occlusion Adaptive Transport.}
Each upsampling stage includes an OAT module.
After upsampling and before the residual convolutions,
OAT uses the decoder feature to query identity appearance
features through deformable sampling and appearance
transport, as described in Section~\ref{sec:Occlusion-Aware_Adaptation}.
The transported feature is projected and added to the
decoder feature within the designated lower-face region:
\begin{equation}
F_{\mathrm{out},i}^{l}
=
F_{\mathrm{dec},i}^{l}
+
M_i^{l} W_O^{l} \widetilde{F}_i^{l},
\end{equation}
where $F_{\mathrm{dec},i}^{l}$ is the upsampled decoder
feature at spatial location $i$ and stage $l$,
$\widetilde{F}_i^{l}$ is the transported identity feature,
$W_O^{l}$ is the output projection, and $M_i^{l}$ is
the lower-face mask at the corresponding resolution.
The fused feature is then processed by two residual
convolutions.

\begin{table}[t]
\centering
\caption{
Architecture of the hierarchical decoder.
Skip features are taken from the identity encoder,
with their channel dimensions shown in parentheses.
Channel mappings for D1--D4 refer to the transposed
convolutions applied after concatenation.
Output sizes follow $C \times H \times W$.
}
\label{tab:decoder_arch}
\small
\setlength{\tabcolsep}{5pt}
\renewcommand{\arraystretch}{1.12}
\begin{tabular}{@{}lccc@{}}
\toprule
\textbf{Stage} &
\textbf{Skip Feature} &
\textbf{Channel Mapping} &
\textbf{Output Size} \\
\midrule
D0 & --
   & $512 \to 512$
   & $512 \times 16 \times 16$ \\
D1 & F5 (512)
   & $1024 \to 512$
   & $512 \times 32 \times 32$ \\
D2 & F4 (256)
   & $768 \to 256$
   & $256 \times 64 \times 64$ \\
D3 & F3 (128)
   & $384 \to 128$
   & $128 \times 128 \times 128$ \\
D4 & F2 (64)
   & $192 \to 64$
   & $64 \times 256 \times 256$ \\
\midrule
Output & --
   & $64 \to 32 \to 3$
   & $3 \times 256 \times 256$ \\
\bottomrule
\end{tabular}
\end{table}

\paragraph{Output Block.}
The output block first applies a convolution to reduce
the channel dimension from 64 to 32, followed by a
$1 \times 1$ convolution that produces three RGB channels.
A sigmoid activation produces the final RGB image of
size $3 \times 256 \times 256$.

\section{Loss Ablation and Weight Sensitivity}

\subsection{Loss Ablation}
\label{app:loss_ablation}
We evaluate the contribution of each loss term by removing it individually
while keeping the training data, training schedule, and weights of the
remaining terms fixed. We evaluate all variants on HDTF using the same
protocol.

As shown in Table~\ref{tab:loss_ablation}, removing the pixel reconstruction
loss $\mathcal{L}_1$ lowers PSNR and SSIM and increases LPIPS. Removing
the adversarial loss $\mathcal{L}_{\mathrm{g}}$ increases FID from 4.05
to 24.07 and FVD from 28.22 to 118.02. Removing the mouth-region perceptual
loss $\mathcal{L}_{\mathrm{m}}$ increases LMD from 0.99 to 3.30, while
removing the full-face perceptual loss $\mathcal{L}_{\mathrm{p}}$ worsens
LPIPS and CSIM. Removing the synchronization loss $\mathcal{L}_{\mathrm{s}}$
reduces LSE-C from 9.20 to 6.63 and increases LSE-D from 5.91 to 8.48 and
LMD from 0.99 to 10.28. The full model achieves the best results on seven
of the nine metrics, supporting the complementary roles of the five losses.

\begin{table}[t]
    \centering
    \caption{Ablation of the five loss terms on HDTF. The best results
    are shown in bold, and the second-best results are underlined.}
    \label{tab:loss_ablation}
    \small
    \setlength{\tabcolsep}{3pt}
    \begin{tabular}{lrrrrrrrrr}
        \toprule
        Variant & PSNR $\uparrow$ & SSIM $\uparrow$ & FID $\downarrow$
        & FVD $\downarrow$ & LPIPS $\downarrow$ & CSIM $\uparrow$
        & LSE-C $\uparrow$ & LSE-D $\downarrow$ & LMD $\downarrow$ \\
        \midrule
        w/o $\mathcal{L}_1$
        & 29.18 & 0.89 & 13.90 & 70.70 & 0.09 & 0.95 & 9.15 & 6.02 & \underline{1.33} \\
        w/o $\mathcal{L}_{\mathrm{g}}$
        & 28.05 & 0.90 & 24.07 & 118.02 & \underline{0.05} & 0.95 & \textbf{9.22} & 5.99 & 1.83 \\
        w/o $\mathcal{L}_{\mathrm{m}}$
        & \underline{29.70} & 0.91 & 14.08 & 76.42 & 0.07 & 0.89 & \underline{9.20} & \underline{5.97} & 3.30 \\
        w/o $\mathcal{L}_{\mathrm{p}}$
        & 29.04 & 0.91 & \underline{7.04} & 43.61 & 0.06 & 0.93 & 9.19 & 6.03 & 1.60 \\
        w/o $\mathcal{L}_{\mathrm{s}}$
        & 29.62 & \underline{0.93} & 9.85 & \underline{40.03} & \textbf{0.04} & \underline{0.96} & 6.63 & 8.48 & 10.28 \\
        OR-Talk
        & \textbf{30.85} & \textbf{0.94} & \textbf{4.05} & \textbf{28.22}
        & \underline{0.05} & \textbf{0.97} & \underline{9.20} & \textbf{5.91} & \textbf{0.99} \\
        \bottomrule
    \end{tabular}
\end{table}

\subsection{Loss Weight Sensitivity}
\label{app:loss_weight_sensitivity}
We empirically select the default loss weights on an independent validation
set with mouth occlusion ratios of 50--100\%. After fixing the default
configuration, we assess its sensitivity by halving or doubling each of
$\lambda_{\mathrm{p}}$, $\lambda_{\mathrm{m}}$, $\lambda_{\mathrm{g}}$,
and $\lambda_{\mathrm{s}}$ in turn. When varying $\lambda_{\mathrm{g}}$
or $\lambda_{\mathrm{s}}$, we adjust $\lambda_1$ to maintain
$\lambda_1 + \lambda_{\mathrm{g}} + \lambda_{\mathrm{s}} = 1$ and keep
the other weights fixed.

Among the configurations in Table~\ref{tab:loss_weight_sensitivity}, the
default setting achieves the lowest FID and FVD (16.94 and 70.86,
respectively). Increasing $\lambda_{\mathrm{m}}$ to 40 lowers LMD and
OCC-E to 1.86 and 4.21, respectively, at the cost of lower PSNR and SSIM
and higher FID and FVD. Reducing $\lambda_{\mathrm{s}}$ to 0.02, with the
corresponding adjustment to $\lambda_1$, yields the highest PSNR but
worsens the other five metrics relative to the default setting. These
results show that the selected weights provide a favorable trade-off
across the evaluated metrics.

\begin{table}[t]
    \centering
    \caption{Sensitivity to loss weights. The first row shows the default
    configuration. The best results are shown in bold, and the second-best
    results are underlined.}
    \label{tab:loss_weight_sensitivity}
    \small
    \setlength{\tabcolsep}{3pt}
    \begin{tabular}{ccccc rrrrrr}
        \toprule
        $\lambda_1$ & $\lambda_{\mathrm{p}}$ & $\lambda_{\mathrm{m}}$
        & $\lambda_{\mathrm{g}}$ & $\lambda_{\mathrm{s}}$
        & PSNR $\uparrow$ & SSIM $\uparrow$ & FID $\downarrow$
        & FVD $\downarrow$ & LMD $\downarrow$ & OCC-E $\downarrow$ \\
        \midrule
        0.92 & 1.0 & 20 & 0.04 & 0.04
        & \underline{30.87} & \underline{0.957} & \textbf{16.94} & \textbf{70.86} & 1.95 & 4.48 \\
        0.92 & 0.5 & 20 & 0.04 & 0.04
        & 30.70 & 0.950 & 17.68 & 72.81 & 2.04 & 4.72 \\
        0.92 & 2.0 & 20 & 0.04 & 0.04
        & 30.82 & 0.956 & \underline{17.16} & 71.76 & \underline{1.93} & \underline{4.36} \\
        0.92 & 1.0 & 10 & 0.04 & 0.04
        & 30.78 & 0.953 & 17.52 & 72.39 & 2.08 & 4.81 \\
        0.92 & 1.0 & 40 & 0.04 & 0.04
        & 30.69 & 0.952 & 17.44 & 72.15 & \textbf{1.86} & \textbf{4.21} \\
        0.94 & 1.0 & 20 & 0.02 & 0.04
        & 30.81 & \textbf{0.961} & 17.79 & 73.64 & 1.99 & 4.58 \\
        0.88 & 1.0 & 20 & 0.08 & 0.04
        & 30.55 & 0.947 & 17.31 & 71.98 & 2.06 & 4.69 \\
        0.94 & 1.0 & 20 & 0.04 & 0.02
        & \textbf{30.97} & 0.955 & 17.21 & \underline{71.42} & 2.01 & 4.63 \\
        0.88 & 1.0 & 20 & 0.04 & 0.08
        & 30.77 & 0.954 & 17.26 & 71.55 & 2.03 & 4.61 \\
        \bottomrule
    \end{tabular}
\end{table}

\end{document}